\documentclass[11pt,a4paper]{article}

\PassOptionsToPackage{table}{xcolor}

\usepackage[utf8]{inputenc}
\usepackage[T1]{fontenc}
\usepackage{XCharter}
\usepackage[authoryear,round]{natbib}
\usepackage{microtype}
\usepackage{xcolor}
\usepackage{tcolorbox}
\tcbuselibrary{listings,breakable,skins}
\usepackage{listings}
\usepackage[
  a4paper,
  left=2.5cm,
  right=2.5cm,
  top=2.8cm,
  bottom=2.5cm,
  headheight=16pt,
  headsep=10pt,
  footskip=24pt
]{geometry}
\usepackage{graphicx}
\usepackage{caption}
\usepackage{subcaption}
\usepackage{float}
\usepackage{afterpage}
\usepackage{booktabs}
\usepackage{longtable}
\usepackage{enumitem}
\usepackage{array}
\usepackage{ragged2e}
\usepackage{amsmath}
\usepackage{amsfonts}
\usepackage{mathtools}
\usepackage[xcharter,bigdelims,vvarbb]{newtxmath}
\SetMathAlphabet{\mathbf}{normal}{OT1}{cmr}{bx}{n}
\usepackage{adjustbox}
\usepackage{tabularx}
\usepackage{csquotes}
\usepackage{pifont}
\usepackage{CJKutf8}
\usepackage{titlesec}
\usepackage{titling}
\usepackage{hyperref}
\usepackage{tikz}
\usepackage{xltabular}
\usepackage{eso-pic}
\usepackage{xspace}
\usepackage{setspace}
\usepackage[nameinlink]{cleveref}
\Crefname{equation}{Eq.}{Eqs.}

\definecolor{tealblue}{RGB}{16, 102, 102}
\definecolor{tealblueLight}{RGB}{232, 245, 244}
\definecolor{brightteal}{RGB}{45, 170, 165}
\definecolor{headerbg}{RGB}{240, 242, 245}
\definecolor{goodgreen}{RGB}{40, 140, 60}
\definecolor{badred}{RGB}{200, 50, 50}
\definecolor{principlebg}{RGB}{248, 249, 250}
\definecolor{ourrowbg}{RGB}{237,247,238}

\hypersetup{
  colorlinks=true,
  linkcolor=tealblue,
  citecolor=brightteal,
  urlcolor=brightteal
}
\newcommand{\jitbodyfont}{\fontsize{10.5pt}{13.7pt}\selectfont}
\newcommand{\jitabstractfont}{\fontsize{9.8pt}{12.6pt}\selectfont}
\newcommand{\jitsectionfont}{\fontsize{13pt}{15.5pt}\selectfont}
\newcommand{\jitsubsectionfont}{\fontsize{11.2pt}{13.8pt}\selectfont}
\newcommand{\jitsubsubsectionfont}{\fontsize{10.5pt}{13.2pt}\selectfont}

\AtBeginDocument{\jitbodyfont}
\pretitle{\par\begingroup\centering}
\posttitle{\par\endgroup\vspace{0.2em}}
\preauthor{\par\begingroup\centering\jitbodyfont}
\postauthor{\par\endgroup\vspace{0.15em}}
\predate{}
\postdate{}

\titleformat{\section}{\jitsectionfont\bfseries\color{tealblue}}{\thesection}{0.7em}{}
\titleformat{\subsection}{\jitsubsectionfont\bfseries\color{tealblue}}{\thesubsection}{0.7em}{}
\titleformat{\subsubsection}{\jitsubsubsectionfont\bfseries\color{tealblue}}{\thesubsubsection}{0.7em}{}
\titleformat{\paragraph}[runin]{\jitbodyfont\bfseries\color{tealblue}}{}{0pt}{}

\titlespacing*{\section}{0pt}{2.8ex plus 0.8ex minus 0.4ex}{0.8ex}
\titlespacing*{\subsection}{0pt}{2.3ex plus 0.6ex minus 0.3ex}{0.55ex}
\titlespacing*{\subsubsection}{0pt}{1.9ex plus 0.5ex minus 0.2ex}{0.4ex}
\titlespacing*{\paragraph}{0pt}{1.3ex plus 0.4ex minus 0.2ex}{0.65em}

\renewenvironment{abstract}
  {\par\vspace{0.3em}
   \begin{tcolorbox}[
     enhanced,
     width=0.96\textwidth,
     center,
     colback=tealblueLight,
     colframe=tealblueLight,
     boxrule=0pt,
     arc=2pt,
     left=10pt,
     right=10pt,
     top=6pt,
     bottom=7pt,
     before skip=0pt,
     after skip=0pt
   ]
   {\centering
     \fontsize{10.5pt}{12.2pt}\selectfont\bfseries\color{tealblue}Abstract\par}
   \vspace{0.1em}
   \jitabstractfont\setlength{\parindent}{0pt}\setlength{\parskip}{3pt}\ignorespaces}
  {\end{tcolorbox}\par\vspace{0.1em}}

\setlist[itemize]{
  itemsep=2.5pt,
  parsep=0pt,
  topsep=4pt,
  partopsep=0pt,
  leftmargin=*
}

\DeclareCaptionFont{jitcaption}{\fontsize{9.2pt}{11.5pt}\selectfont}
\DeclareCaptionFont{jitsubcaption}{\fontsize{8.7pt}{10.7pt}\selectfont}
\usepackage{multirow}
\newcommand{\ourmethod}{Mem-\ensuremath{\infty}}
\newcommand{\projectlink}{\texttt{\href{https://bingreeky.github.io/mem-infinity}{bingreeky.github.io/mem-infinity}}}
\newcommand{\ghlink}{\texttt{\href{https://github.com/bingreeky/mem-infinity}{bingreeky/mem-infinity}}}
\newcommand{\resourceicon}[1]{\raisebox{-0.18em}{\includegraphics[height=1em]{figures/#1.pdf}}}
\newcommand{\institutionlogoheight}{0.633333cm}
\newcommand{\PlaceFirstPageLogo}{\AddToShipoutPictureFG*{\put(\LenToUnit{\dimexpr1in+\oddsidemargin\relax},\LenToUnit{\dimexpr\paperheight-1.72cm\relax}){\makebox(0,0)[lt]{\includegraphics[height=\institutionlogoheight]{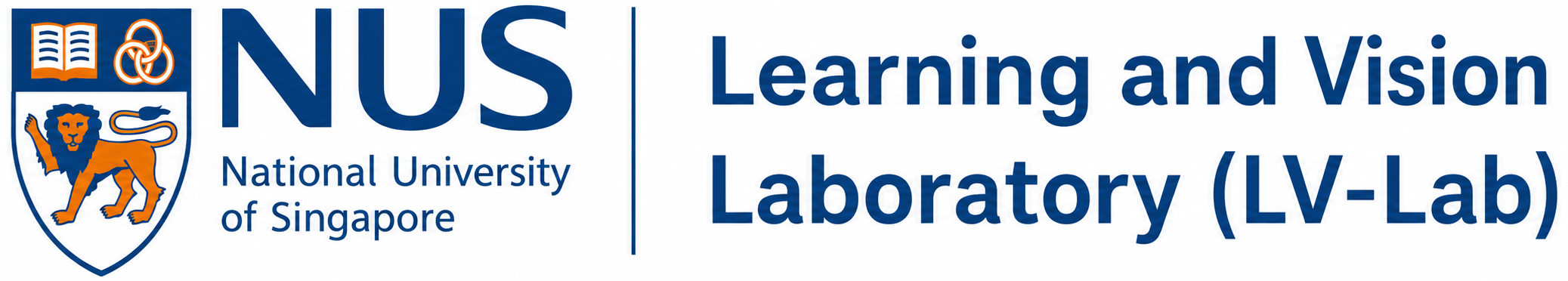}\hspace{0.7cm}\includegraphics[height=\institutionlogoheight]{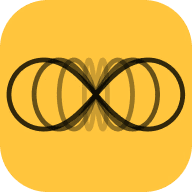}\hspace{0.12cm}\raisebox{0.133333cm}{\includegraphics[height=0.366667cm]{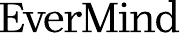}}\hspace{0.08cm}\raisebox{0.133333cm}{\fontsize{13.333333pt}{13.333333pt}\selectfont AI}}}\put(\LenToUnit{\dimexpr1in+\oddsidemargin+\textwidth\relax},\LenToUnit{\dimexpr\paperheight-2.1cm\relax}){\makebox(0,0)[rt]{\small 2026-12}}\put(\LenToUnit{\dimexpr1in+\oddsidemargin\relax},\LenToUnit{\dimexpr\paperheight-2.5cm\relax}){\makebox(0,0)[lt]{\rule{\textwidth}{0.4pt}}}}}
\title{\vspace*{-0.5cm}\includegraphics[width=0.34\textwidth,trim=0 144bp 0 120bp,clip]{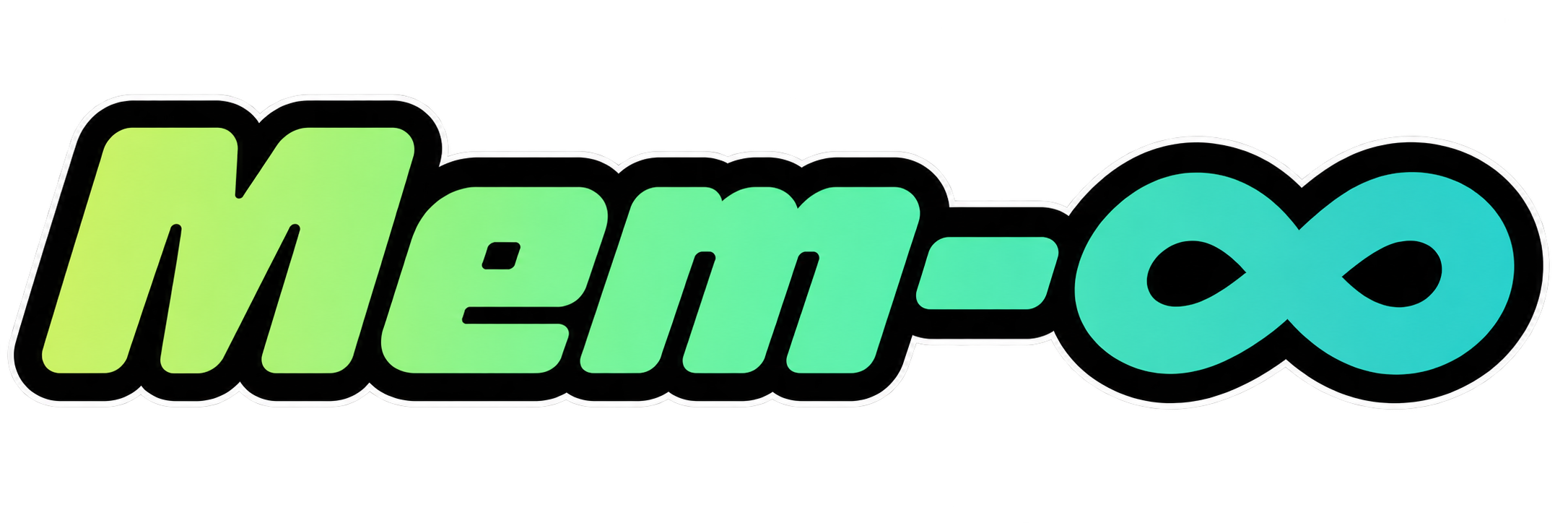}\\[0.45em]
  \fontsize{15pt}{15pt}\selectfont\textbf{Test-time Evolving Memory Embedding Models}}
\newcommand{\affiliationlogo}[1]{\raisebox{-0.35em}{\includegraphics[height=1.35em]{#1}}}
\author{\affiliationlogo{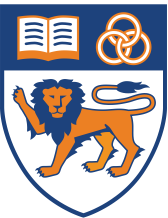}\; LV-NUS Lab\qquad
  \affiliationlogo{figures/evermind-favicon.png}\; EverMind AI}
\date{}
\vspace{-2em}

\begin{document}
\PlaceFirstPageLogo
\maketitle
\vspace{-0.5em}
\begin{abstract}
Long-term memory supports foundation-model agents across sessions and tasks.
Existing memory harnesses entrust memory formation, revision, retention, and recall to elaborate, hand-designed external scaffolds.
We explore a scalable, end-to-end alternative with \ourmethod{}, a family of memory embedding models (\ourmethod-1B and \ourmethod-4B) that perform these functions through an evolving episodic state.
\ourmethod{} realizes \emph{impressionistic generative memory}: a learned parameter updater continually accumulates incoming experience into an associative state that reshapes the memory generator's parameters through low-rank coupling.
For each question, the evolving generator produces a hazy memory embedding just in time for evidence retrieval.
We train \mbox{\ourmethod{}} with \textbf{(i)} contrastive evidence supervision and replay to learn accurate, persistent recall and \textbf{(ii)} embedding-space reinforcement learning to improve downstream utility.
With naive RAG, \ourmethod-4B achieves 95.0\% accuracy on LoCoMo; with simple multi-turn agentic RAG, it reaches 77.0\% on BEAM-1M, exceeding Hindsight, Zep and Mem0.
\ourmethod can also empower exsiting memory harnesses: combining \ourmethod-1B with EverOS raises its HaluMem-Medium correctness to 87.8\%.
These results establish test-time evolving memory embedding models as a compact foundation for accurate and efficient agentic memory.
Learning memory dynamics within the model offers a scalable path to fast recall with less reliance on elaborate external workflows.

\vspace{0.6em}
{\raggedright\setlength{\parskip}{0pt}\renewcommand{\arraystretch}{1.08}
\begin{tabular}{@{}c@{\hspace{0.55em}}l@{\hspace{0.5em}}l@{}}
\resourceicon{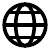} & \textbf{Website:} & \projectlink\\
\resourceicon{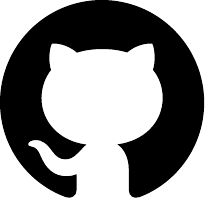} & \textbf{GitHub:} & \ghlink
\end{tabular}\par}
\vspace{0.25em}
\end{abstract}

\par\noindent
\begin{minipage}{\textwidth}
\centering
\vspace{0.4em}
\includegraphics[width=0.94\linewidth]{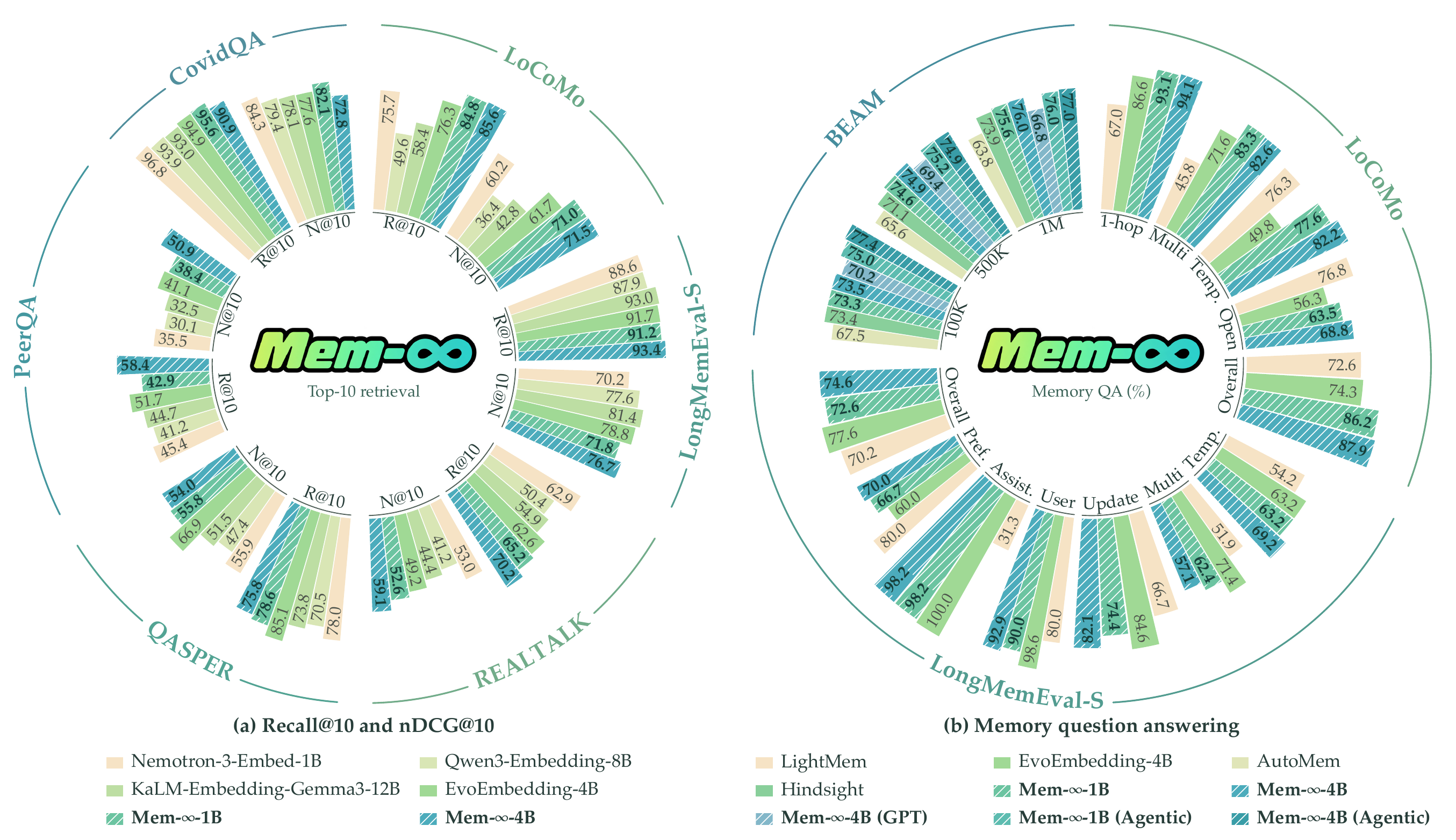}
\vspace{-0.3em}
\captionof{figure}{\textbf{Strong memory embeddings, stronger with agentic retrieval.} Left: top-10 retrieval (\Cref{tab:retrieve_topk_results}). Right: LoCoMo, LongMemEval-S, and BEAM QA (\Cref{tab:locomo_results,tab:longmemeval_results,tab:beam_results}), under their listed evaluation settings. Agentic RAG further improves BEAM; GPT denotes GPT-4.1-Mini.}
\label{fig:radial_overview}
\end{minipage}
\clearpage

\begin{figure}[!t]
\centering
\includegraphics[width=\textwidth]{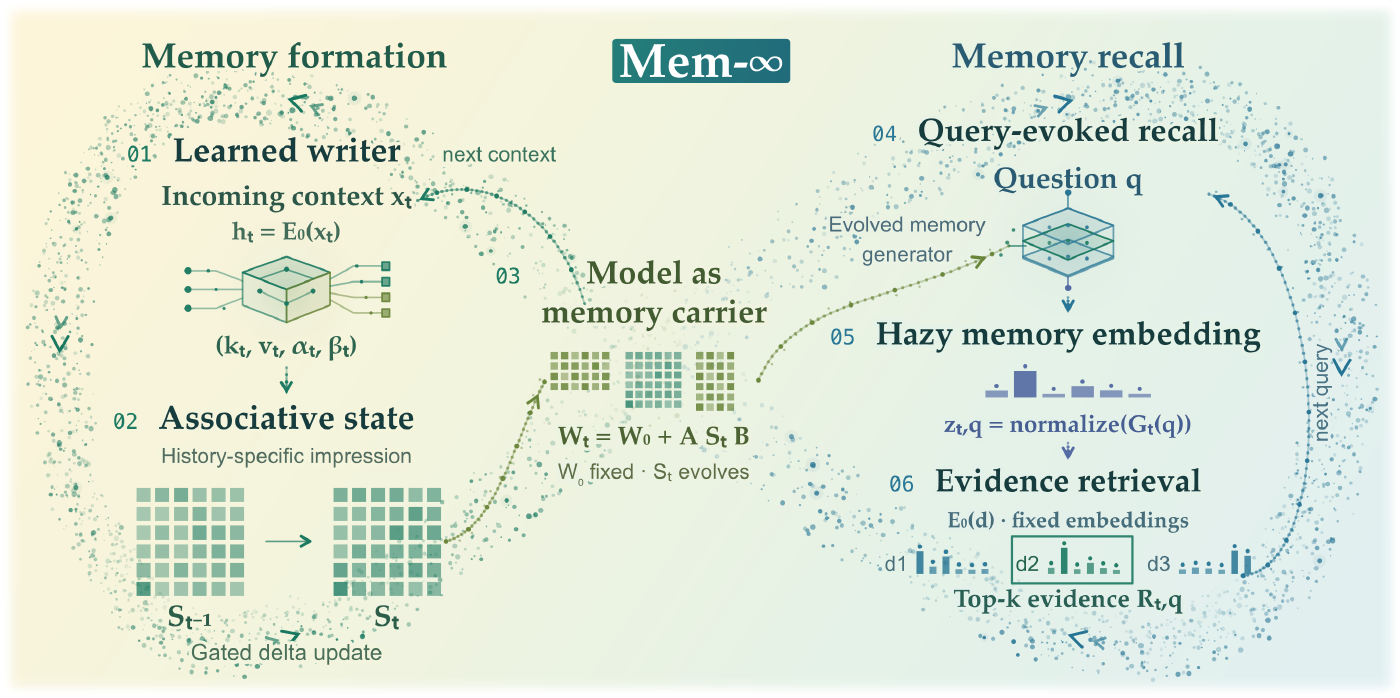}
\caption{\textbf{Memory formation and recall in \ourmethod{}.} Incoming contexts form a hazy associative state that evolves the memory generator; each question evokes a memory embedding that retrieves relevant evidence from the archive.}
\label{fig:memory_formation_recall}
\end{figure}

\afterpage{\begin{figure}[!t]
\centering
\includegraphics[width=\textwidth]{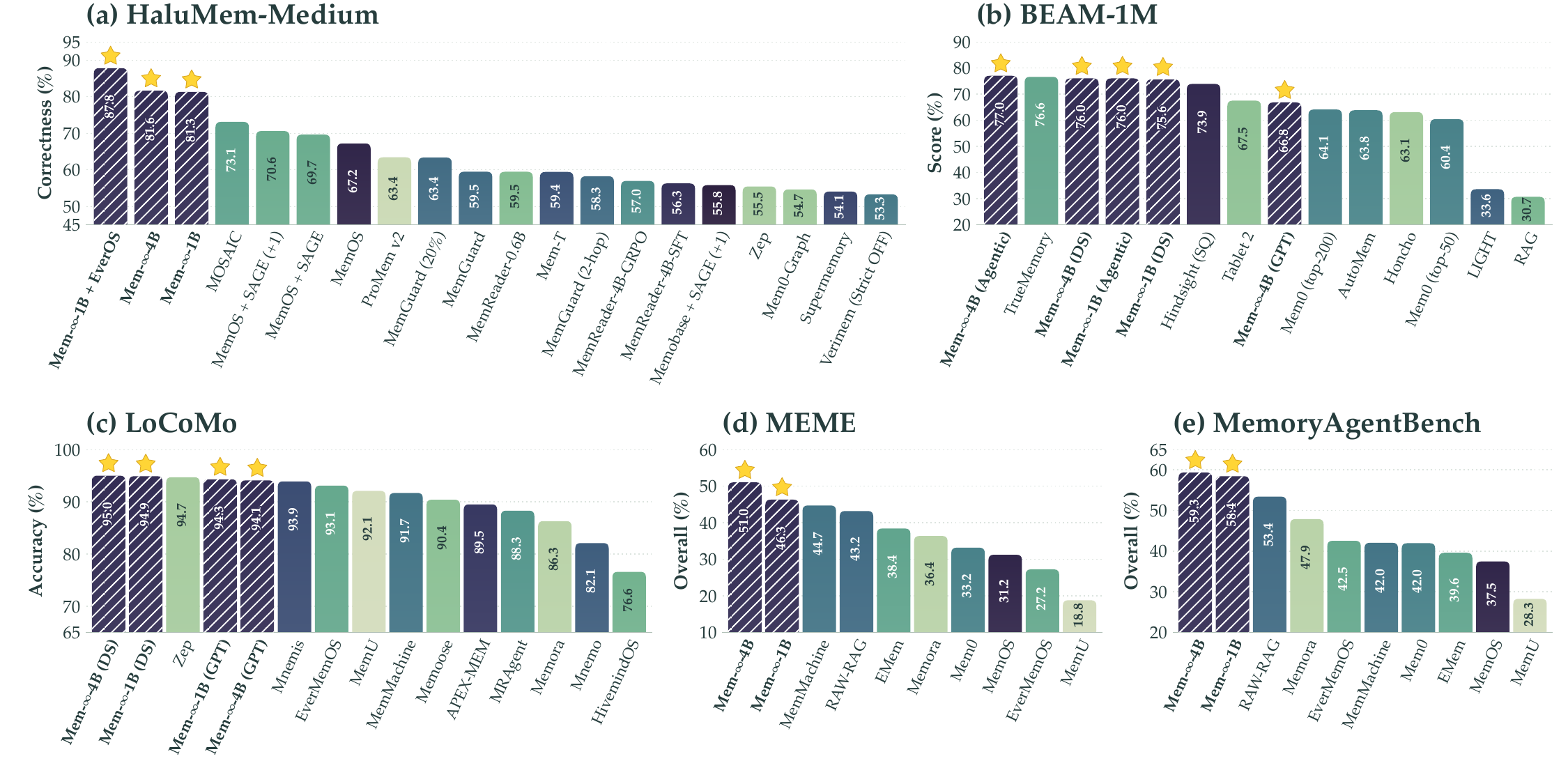}
\caption{\textbf{Memory question answering across benchmarks:} overall scores from \Cref{tab:locomo_sota,tab:beam_results,tab:halumem_medium_qa,tab:meme_memoryagentbench}, including the 20 HaluMem configurations with highest correctness, under the model settings listed in those tables. Gold stars mark \ourmethod{}, using Naive RAG unless Agentic RAG or a harness is named. DS/GPT denote the DeepSeek/GPT answer models listed in the tables; SQ denotes single-query retrieval.}
\label{fig:high_performance_overview}
\end{figure}
}

\section{Introduction}
Long-term memory is becoming essential as agents powered by increasingly capable foundation models pursue goals across sessions, tasks, and changing environments~\citep{hu2025memoryage}. An agent's usefulness depends on carrying forward user preferences, accumulated knowledge, prior decisions, and lessons from experience. Memory harnesses provide this continuity by deciding what to preserve, how to organize it, and when to bring it back into the agent's context. Open-source systems such as Mem0 and EverMemOS~\citep{chhikara2025mem0,hu2026evermemos}, coding agents such as Codex and Claude Code~\citep{openaiCodexMemory,anthropicClaudeMemory}, and personal agents such as OpenAI's dots and Meta's Muse~\citep{openaiDotsMemory,meta2026muse} reflect the same demand: accumulated experience must remain useful as work continues. Memory has consequently become an operational foundation for personal assistance, deep research, and long-horizon work.

Across this expanding design space, embedding models remain a foundational tool for fast semantic retrieval~\citep{zhang2025qwen3,nvidia2026nemotron3embed}. Let $x_t$ be the context arriving at step $t$, $\mathbf D_t$ the memory records available after that step, and $\mathbf E_{\theta_0}$ an embedding encoder with fixed parameters $\theta_0$. A common division of labor is
\begin{equation}
\label{eq:intro_static_memory}
\underbrace{\mathbf D_{t-1}\xrightarrow{x_t;\,\text{harness}}\mathbf D_t}_{\text{memory organization}},
\qquad
\underbrace{\boldsymbol z_{t,q}=\frac{\mathbf E_{\theta_0}(q)}{\|\mathbf E_{\theta_0}(q)\|_2}}_{\text{frozen query encoding}},
\end{equation}
where $q$ is a question and $\boldsymbol z_{t,q}$ its normalized retrieval embedding. A record $d$ has normalized embedding $\boldsymbol e_d=\mathbf E_{\theta_0}(d)/\|\mathbf E_{\theta_0}(d)\|_2$; ranking records by $\boldsymbol z_{t,q}^{\top}\boldsymbol e_d$ produces the top-$k$ evidence set $\mathbf R_{t,q}$. Around this primitive, a harness can extract facts, consolidate summaries, maintain graphs, fuse retrieval rankings, or orchestrate multiple search rounds~\citep{chhikara2025mem0,hu2026evermemos,singh2025agenticrag}. File-based agents additionally expose memory through direct filesystem operations~\citep{xiao2026zeromem,anthropicClaudeMemory}. These workflows increasingly adapt how information is stored and accessed, while reusable embedding backbones commonly remain frozen. The evolving records $\mathbf D_t$ thus carry memory, and the encoder $\mathbf E_{\theta_0}$ remains a fixed tool for accessing it.

Explicit memory designs have become increasingly sophisticated, spanning Hy Memory's cognitive hierarchy~\citep{fei2026memorybeyondrecall}, Codex's extraction and consolidation stages~\citep{openaiCodexMemory}, LightMem's sensory filtering and sleep-time consolidation~\citep{fang2025lightmem}, and EverMemOS's episodic traces, thematic organization, and reconstructive retrieval~\citep{hu2026evermemos}. Yet this sophistication still rests on human choices about memory layers, representations, and write--read workflows. The Bitter Lesson~\citep{sutton2019bitter} points toward a more promising direction: learning the organizing process itself through general methods that improve with data and computation. \textbf{What if the embedding model itself became an evolving carrier of memory?} Incoming experience could reshape how the model organizes and recalls that experience, making memory formation and retrieval jointly learnable. This view offers two advantages. \textbf{(i) Learned organization:} formation, revision, and selective retention are optimized jointly for the evidence that future questions need. \textbf{(ii) Just-in-time recall:} each question evokes its own continuous recall cue from a generator already shaped by the accumulated history.

We bring these two aims---learned memory organization and just-in-time recall---together in the notion of a \textbf{memory embedding model}, which we formalize below.

\begin{tcolorbox}[
  enhanced,
  colback=tealblueLight,
  colframe=tealblue,
  boxrule=0.5pt,
  arc=2pt,
  left=9pt,right=9pt,top=6pt,bottom=6pt,
  title={Definition: A Test-time Evolving Memory Embedding Model},
  fonttitle=\jitbodyfont\bfseries,
  coltitle=white,
  before skip=8pt,after skip=8pt
]
A \textbf{memory embedding model} is an embedding generator $\mathbf G_t$ whose mapping from questions to recall cues evolves with the incoming context stream:
\begin{equation}
\label{eq:intro_memory_embedding}
\underbrace{\mathbf G_{t-1}\xrightarrow{x_t}\mathbf G_t}_{\text{memory formation}},
\qquad
\underbrace{\boldsymbol z_{t,q}=\frac{\mathbf G_t(q)}{\|\mathbf G_t(q)\|_2}}_{\text{question-specific recall}}.
\end{equation}
Incoming contexts reshape the model's memory; each question $q$ evokes a normalized embedding $\boldsymbol z_{t,q}$ shaped by that accumulated experience. The embedding retrieves evidence $\mathbf R_{t,q}$ from $\mathbf D_t$, bringing memory formation and recall into the same evolving model.
\end{tcolorbox}

We introduce \ourmethod{}, a family of memory embedding models (\ourmethod-1B and \ourmethod-4B) that turns a stream of experience into an evolving generator of recall cues (\Cref{fig:memory_formation_recall}). Technically, a learned writer $\mathbf F_\phi$ accumulates incoming contexts into a compact associative state $\mathbf S_t$, which modulates the generator's attention projections through learned low-rank parameter coupling. Each question then evokes a cue from the current generator to retrieve evidence whose embeddings are precomputed by a fixed encoder, making one accumulated impression useful for many distinct questions. We train \ourmethod{} end to end with \textbf{(i)} contrastive evidence supervision and replay to learn accurate, persistent recall and \textbf{(ii)} embedding-space reinforcement learning to improve downstream utility. This couples memory formation to its subsequent use: experience changes the generator, and the generator changes what the agent can recall.

Our experiments yield three central observations (\Cref{fig:radial_overview}). \textbf{(i) Strong memory with simple RAG.} With naive RAG, \ourmethod-4B reaches 95.0\% LoCoMo accuracy, surpassing Zep's 94.7\%; with simple multi-turn agentic RAG, it reaches 77.0\% on BEAM-1M, exceeding Hindsight's 73.9\% (\Cref{tab:locomo_sota,tab:beam_results}). \textbf{(ii) Further gains within memory harnesses.} Combining \ourmethod-1B with EverOS raises its HaluMem-Medium correctness from 81.3\% with naive RAG to 87.8\% (\Cref{tab:halumem_medium_qa}). \textbf{(iii) Effective memory evolution.} Controlled state substitutions, writer interventions, and continued-write experiments isolate the contributions of learned parameter coupling and history-specific state updates, showing how test-time evolution improves recall and preserves access to earlier evidence (\Cref{sec:ablation_study,sec:sensitivity_analysis,sec:mechanism_analysis,sec:case_study}).

Our contributions are threefold:
\begin{itemize}[leftmargin=*,itemsep=3pt,topsep=3pt]
  \item \textbf{Memory Embedding Models.} We formulate memory as the learned, test-time evolution of an embedding generator, bringing memory formation and question-specific recall into a common, end-to-end trainable process.
  \item \textbf{The \ourmethod{} family.} We develop \ourmethod-1B and \ourmethod-4B with associative memory states and learned parameter coupling. Through hazy memory embeddings generated on demand, \ourmethod{} refines recall as experience accumulates to support agents\textquotesingle{} actions and decisions.
  \item \textbf{Empirical validation.} We demonstrate state-of-the-art performance in the retrieval and memory benchmarks, substantial gains within established memory harnesses, and the effectiveness of memory evolution through extensive ablations and mechanism analyses.
\end{itemize}

\section{Related Work}
\paragraph{Agent Memory System.}
Agent memory serves three complementary purposes: preserving knowledge, improving behavior through experience, and maintaining the state of an ongoing task~\citep{hu2025memoryage}.
\textbf{(i) Factual memory} sustains user- and environment-specific knowledge across interactions. Its central problem is maintaining the relevance and consistency of evidence as facts and their relations evolve~\citep{chhikara2025mem0,xu2025amem,kang2025memoryos}. This motivates structured consolidation and selective compression~\citep{fang2025lightmem,liu2026simplemem,liao2026leanmem}, alongside direct, provenance-preserving access to original interaction traces~\citep{xiao2026zeromem}.
\textbf{(ii) Experiential memory} converts past successes and failures into competence on subsequent tasks. Its organizing axis is the abstraction of experience: concrete cases, transferable strategies and workflows, and executable skills support reuse at different levels~\citep{zhao2024expel,wang2024awm,fang2025memp,zheng2025skillweaver,wang2026memgovern}. Across these levels, experience can guide decisions through retrieval from explicit repositories or generative reconstruction during reasoning~\citep{fang2025memp,zhang2025memgen}.
\textbf{(iii) Working memory} maintains the active workspace within a task or session. Its design couples information selection with task progress, using consolidation and context reorganization to preserve relevant observations, goals, and intermediate decisions under a bounded context budget~\citep{packer2023memgpt,hu2025hiagent,ye2025agentfold}.
These functions interact as persistent knowledge and reusable experience inform the current workspace. We primarily evaluate \ourmethod{} on factual memory scenarios.

\paragraph{Embedding Models and RAG.}
Research on retrieval advances along two complementary axes: learning how relevance is represented and controlling how evidence is acquired.
\textbf{(i) Embedding models} map queries and evidence into a shared vector space, with progress driven by multilingual and multi-granularity supervision, foundation-model scaling, and task-specific distillation~\citep{wang2024e5,chen2024m3,zhang2025qwen3,zhao2025kalm,akram2026jina}. For long-context and memory retrieval, relevance additionally depends on the surrounding discourse and the history available at query time. Contextual document encoding and recurrent memory-conditioned representations make these dependencies part of the retrieval model~\citep{conti2025conteb,nie2026evoembedding}.
\textbf{(ii) Agentic RAG} treats evidence acquisition as a process that can be structured and controlled~\citep{singh2025agenticrag}. At indexing time, hierarchical abstraction and relational organization expose evidence at different granularities and connect information across passages~\citep{sarthi2024raptor,edge2024graphrag,gutierrez2025hipporag2}. At query time, rewriting, reranking, and retrieval planning determine the information sought, the candidates retained, and the subsequent search actions~\citep{ma2023rewrite,zhang2025qwen3,liu2026simplemem,singh2025agenticrag}. These axes connect context-sensitive relevance estimation with control over the retrieval workflow. \ourmethod{} develops the representation-level route by using an evolving memory state to condition query encoding while retaining precomputed document embeddings.

\paragraph{Latent Memory.}
Latent memory can be understood through three coupled design choices: its representational carrier, the operations applied to it, and the purpose it serves~\citep{hu2025memoryage}.
\mbox{\textbf{(i) Representation}} determines how experience enters later computation. Latent tokens, persistent hidden-state pools, and structured slots provide different ways to organize continuous memory~\citep{wang2024memoryllm,wang2025mplus,kang2025lm2,zheng2026latentmemory}.
\mbox{\textbf{(ii) Operations}} span reuse and reorganization of existing states, transformation through compression or selective writes, and task-conditioned reconstruction~\citep{yan2026memdefrag,yang2025gateddelta,qian2025memorag,zhang2025memgen,nie2026evoembedding}. A further design choice is what evolves: stored representations or the mechanism that produces them. Neural-memory and test-time-learning approaches make adaptive memory weights and update rules part of the computation~\citep{sun2025ttt,behrouz2024titans,behrouz2025atlas,behrouz2025nested}.
\mbox{\textbf{(iii) Uses}} span factual knowledge retention, experiential guidance, and working context for ongoing reasoning~\citep{wang2024memoryllm,wang2025mplus,zhang2025memgen,kang2025lm2}. These functions depend on how a representation is formed and invoked, allowing a shared latent medium to support multiple memory purposes~\citep{hu2025memoryage,zhang2025memgen}.
\ourmethod{} uses generator parameter as its memory carrier and latent tokens as memory vehicle, evolves their generator rather than the tokens themselves, and supports both experiential and factual memory.

We especially thank EvoEmbedding~\citep{nie2026evoembedding}, RAW-RAG~\citep{bao2026rawrag}, and OmniMemEval~\citep{memtensor2026omnimemeval} for the codebases, methods, and evaluation resources that substantially supported this work. EvoEmbedding maintains session state in an external latent-token queue, whereas \ourmethod{} learns to accumulate experience in the memory generator itself by evolving its effective parameters. Some quite recent works like RAW-RAG and Memory Tax show that embedding-based retrieval over raw histories provides a strong memory baseline, while complex agentic management can obscure evidence and offer inconsistent gains~\citep{bao2026rawrag,he2026memorytax}. In this context, the proposal of \ourmethod{} is especially promising: an embedding generator itself, rather than heavily engineered harnesses, carries experience and evolves at test time to improve recall.

\paragraph{Test-Time Parameter Adaptation.}
Streaming parameter updates make memory an evolving component of model computation, allowing incoming experience to shape subsequent predictions~\citep{krause2017dynamiceval,wang2024templora}.
Research in this direction develops along three connected axes.
\textbf{(i) Learning update dynamics.} Online learning formulates memory formation through an internal objective that determines what is written and a retention mechanism that governs what persists~\citep{schlag2021fastweights,sun2025ttt,behrouz2025miras}.
Associative-memory updates combine residual correction with selective retention, while neural memory extends the writable function from linear maps to deeper networks~\citep{yang2024deltanet,yang2025gateddelta,hatamizadeh2026gateddelta2,behrouz2024titans,behrouz2025atlas}.
Meta-learning further aligns the update process with its subsequent use in sequence prediction~\citep{tandon2025ttte2e,feng2026inplace}.
\textbf{(ii) Generating contextual parameters.} Hypernetworks amortize adaptation by learning to map available context directly into effective model parameters~\citep{ha2016hypernetworks,phang2022hypertuning}.
Conditioning signals span task descriptions, demonstrations, documents, and interaction histories, supporting both rapid specialization and the reuse of newly encountered knowledge across later queries~\citep{charakorn2025texttolora,chen2024generativeadapter,liu2026shine,charakorn2026doctolora}.
Compositional parameterizations further allow multiple pieces of context to be organized and combined within adapter space~\citep{jukic2026compas}.
\textbf{(iii) Preserving memory through continued adaptation.} Direct parameter updates place substantial demands on the updater: new information must be incorporated while managing interference with stored knowledge and preserving pretrained capabilities~\citep{behrouz2025nested,lu2026locas}.
Selective writes, gated retention, and low-rank corrections regulate how evolving memory influences model computation~\citep{yang2025gateddelta,lei2026deltamem,zhang2026metis,li2026memt}.
Compact memory states capture an evolving impression of the stream within a controlled update space, offering a promising route to robust memory adaptation~\citep{lei2026deltamem,zhang2026metis}.

\vspace{0.35cm}

\section{Method}
\label{sec:method}
\begin{figure}[!t]
\centering
\includegraphics[width=\textwidth]{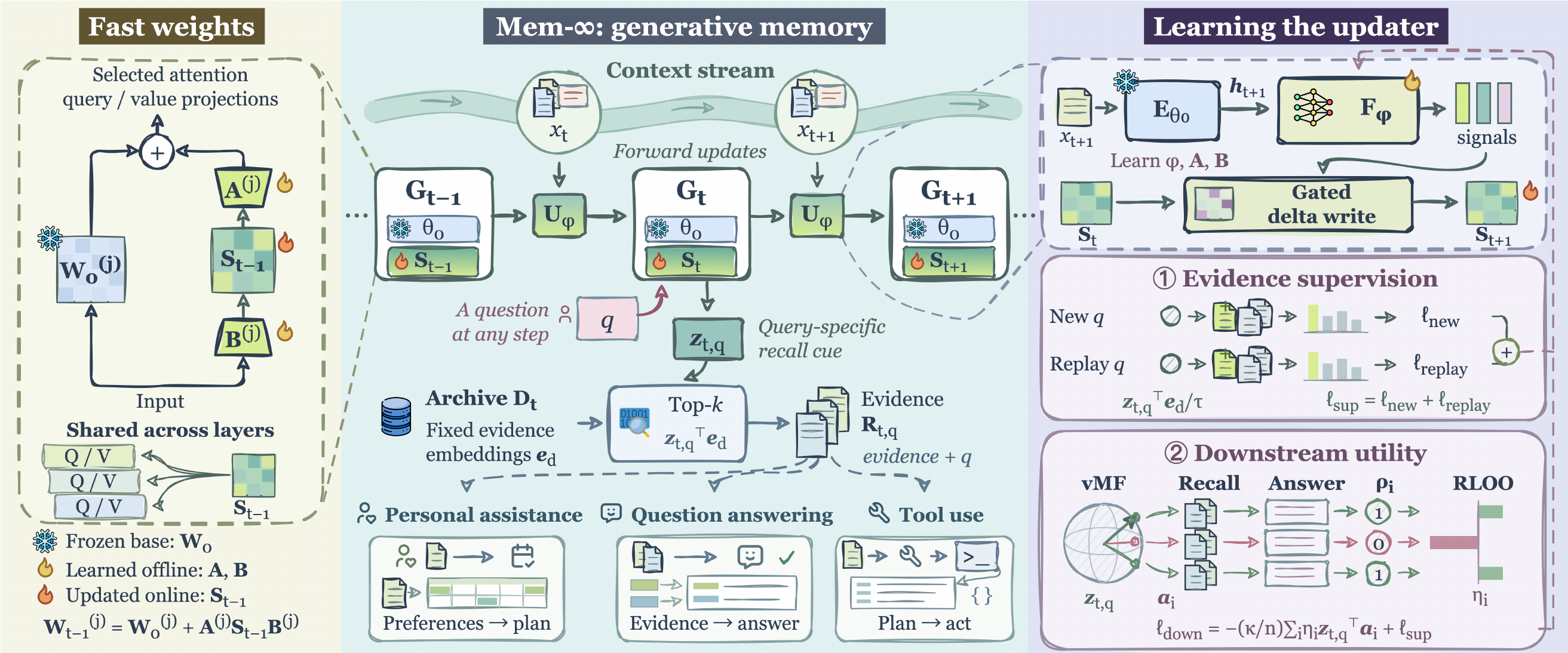}
\caption{\textbf{Overview of \ourmethod{}.} \textbf{Left:} A shared associative state $\mathbf{S}_t$ modulates selected query and value projections through learned matrices $\mathbf{A}^{(j)}$ and $\mathbf{B}^{(j)}$, while base weights $\mathbf{W}_0^{(j)}$ remain fixed. \textbf{Center:} Contexts drive forward updates of the memory generator; each question evokes a recall cue $\boldsymbol{z}_{t,q}$ that retrieves top-$k$ evidence from archive $\mathbf{D}_t$. \textbf{Right:} Offline learning combines evidence supervision on new and replayed questions with reinforcement learning from answer correctness, shaping the updater and parameter coupling for future recall.}
\label{fig:mem_infinity_framework}
\end{figure}

\ourmethod{} connects memory formation, query-specific recall, and offline learning in a single framework, as illustrated in \Cref{fig:mem_infinity_framework}. \textbf{(i) Memory formation} turns incoming contexts into a persistent associative state that modulates the generator's attention projections. \textbf{(ii) Memory recall} uses the evolved generator to express a question as a recall cue and retrieve relevant evidence from an archive of precomputed evidence embeddings. \textbf{(iii) Offline learning} trains the updater and parameter coupling through evidence supervision with replay and reinforcement learning from answer correctness. Together, these components let one evolving impression support many questions as experience accumulates.

\subsection{Overview: Impressionistic Generative Memory}
\ourmethod{} treats memory as a persistent latent impression that gives rise to different recollections under different cues. Experience shapes a memory generator, and a question evokes a continuous recall cue that locates relevant evidence. Let $\mathbf{H}_t=(x_1,\ldots,x_t)$ denote a history of contexts, where $x_t$ is an incoming interaction or record at step $t$. An updater $\mathbf{U}_\phi$, parameterized by $\phi$, evolves an initial generator $\mathbf{G}_0$ through $\mathbf{G}_t=\mathbf{U}_\phi(\mathbf{G}_{t-1},x_t)$. Given a question $q$, the resulting generator expresses its accumulated impression through retrieval:
\begin{equation}
\label{eq:memory_overview}
\mathbf{R}_{t,q}
=\underset{d\in\mathbf{D}_t}{\operatorname{Top}_k}
\frac{\mathbf{G}_t(q)^{\top}\mathbf{E}_{\theta_0}(d)}
{\|\mathbf{G}_t(q)\|_2\,\|\mathbf{E}_{\theta_0}(d)\|_2}
=\underset{d\in\mathbf{D}_t}{\operatorname{Top}_k}
\boldsymbol{z}_{t,q}^{\top}\boldsymbol{e}_d,
\end{equation}
where $\mathbf{E}_{\theta_0}$ is a fixed evidence encoder with parameters $\theta_0$, $\mathbf{D}_t$ is the archive of evidence records available at step $t$, and $\operatorname{Top}_k$ returns the $k$ records with the highest similarity. The normalized vectors $\boldsymbol{z}_{t,q}=\mathbf{G}_t(q)/\|\mathbf{G}_t(q)\|_2$ and $\boldsymbol{e}_d=\mathbf{E}_{\theta_0}(d)/\|\mathbf{E}_{\theta_0}(d)\|_2$ are the recall cue and evidence embedding, respectively; $p$ denotes their common embedding dimension and $\|\cdot\|_2$ the Euclidean norm. The retrieved set $\mathbf{R}_{t,q}$ supplies evidence for answer generation.

A single evolved generator can respond to many questions, each exposing a different aspect of the same accumulated experience. The updater should therefore learn to form impressions through their usefulness across these subsequent encounters. We express this goal as an expected utility over complete histories:
\begin{equation}
\label{eq:memory_objective}
\omega^\star
=\underset{\omega=(\phi,\psi)}{\arg\max}\;
\mathbb{E}_{\mathbf{H}\sim p_{\mathrm{hist}}}
\left[\frac{1}{|\mathbf{Q}(\mathbf{H})|}
\sum_{(t,q)\in\mathbf{Q}(\mathbf{H})}
 u\!\left(q,\mathbf{R}_{t,q};\mathbf{H}_t\right)\right],
\end{equation}
where $\psi$ collects the generator's trainable parameters, $\omega$ comprises the parameters learned offline, and $\omega^\star$ denotes the target optimum. The expectation averages histories $\mathbf{H}$ drawn from the distribution $p_{\mathrm{hist}}$; $\mathbf{Q}(\mathbf{H})$ is the set of question events $(t,q)$ associated with a history, and $u$ measures the task utility of the retrieved evidence for $q$ given the preceding contexts $\mathbf{H}_t$. Learning this objective ties each context update to the later uses of the impression it helps form. Its realization calls for a persistent memory that evolves with experience and directly shapes the generator's response to a new cue.

\subsection{Instantiating Memory Dynamics}
To give the generator this persistent impression, we instantiate $\mathbf{U}_\phi$ with a learned writer $\mathbf{F}_\phi$ and a history-specific state $\mathbf{S}_t\in\mathbb{R}^{r\times r}$, where $r$ is the state dimension. Each context is independently represented by $\boldsymbol{h}_t=\mathbf{E}_{\theta_0}(x_t)\in\mathbb{R}^{p}$, and the writer produces $(\boldsymbol{k}_t,\boldsymbol{v}_t,\alpha_t,\beta_t)=\mathbf{F}_\phi(\boldsymbol{h}_t)$. These learned signals instantiate the state transition through a gated delta update~\citep{yang2025gateddelta}:
\begingroup
\postdisplaypenalty=10000
\begin{equation}
\label{eq:memory_formation}
\mathbf{S}_t
=\alpha_t\mathbf{S}_{t-1}
+\beta_t\bigl(\boldsymbol{v}_t-\alpha_t\mathbf{S}_{t-1}\boldsymbol{k}_t\bigr)\boldsymbol{k}_t^{\top},
\qquad \mathbf{S}_0=\mathbf{0},
\end{equation}
where $\boldsymbol{k}_t,\boldsymbol{v}_t\in\mathbb{R}^{r}$ are the write key and value, with $\|\boldsymbol{k}_t\|_2=1$, and the scalar gates $\alpha_t$ and $\beta_t$ control retention and writing, respectively. The residual $\boldsymbol{v}_t-\alpha_t\mathbf{S}_{t-1}\boldsymbol{k}_t$ specifies the content change at the learned address $\boldsymbol{k}_t$. Training shapes these addresses, contents, and gates through their contribution to future recall. Each history begins with its own zero state and retains that state across its constituent sessions, allowing successive contexts to shape a common impression.
\par\endgroup

For this impression to guide recall, it must enter the computation that interprets the current question. We couple the state to the generator's effective parameters through learned matrices $\psi=\{\mathbf{A}^{(j)},\mathbf{B}^{(j)}\}_j$:
\begin{equation}
\label{eq:memory_generator}
\mathbf{W}_t^{(j)}
=\mathbf{W}_0^{(j)}+\mathbf{A}^{(j)}\mathbf{S}_t\mathbf{B}^{(j)},
\qquad
\mathbf{G}_t(q)=\mathbf{G}_{\theta_0,\psi}(q;\mathbf{S}_t),
\end{equation}
where $j$ indexes the adapted projections, $\mathbf{W}_0^{(j)}\in\mathbb{R}^{m_j\times n_j}$ is a frozen projection with output and input dimensions $m_j$ and $n_j$, and $\mathbf{A}^{(j)}\in\mathbb{R}^{m_j\times r}$ and $\mathbf{B}^{(j)}\in\mathbb{R}^{r\times n_j}$ map the shared state into a parameter adjustment. We apply this coupling to selected attention query and value projections, giving the generator episodic fast parameters through which a question evokes its recall cue.

More concretely, we instantiate $\mathbf{F}_\phi$ as a LayerNorm--Linear--SiLU--Linear network with hidden width 256, producing a normalized key, a bounded value, and two scalar gates for $\mathbf{S}_t\in\mathbb{R}^{32\times32}$ ($r=32$). We apply \Cref{eq:memory_generator} to the attention query and value projections in the last four transformer blocks of \ourmethod-1B and blocks 20, 24, 28, and 32 of \ourmethod-4B, with approximately 1.59M and 2.51M trainable parameters, respectively, while freezing the backbones.

Evidence embeddings are precomputed using $\mathbf{E}_{\theta_0}$ as records enter the archive. The resulting stream of contexts continuously reshapes the generator and its subsequent recollections:
\begin{equation}
\label{eq:memory_stream}
\underbrace{\mathbf{G}_0}_{\mathbf{S}_0=\mathbf{0}}
\xrightarrow{x_1;\,\mathbf{U}_\phi}
\underbrace{\mathbf{G}_1}_{\mathbf{S}_1}
\xrightarrow{x_2;\,\mathbf{U}_\phi}\cdots
\xrightarrow{x_t;\,\mathbf{U}_\phi}
\underbrace{\mathbf{G}_t}_{\mathbf{S}_t}
\xrightarrow{q}\boldsymbol{z}_{t,q}
\xrightarrow{\mathbf{D}_t}\mathbf{R}_{t,q},
\end{equation}
where the context transitions are forward evaluations of the learned updater, and the final two transitions evoke a recall cue and retrieve its supporting evidence. Learning optimizes the usefulness of this entire evolving trajectory under \Cref{eq:memory_objective}, while the foundation parameters $\theta_0$ and existing evidence embeddings remain fixed. With the update and recall paths in place, one question remains: how should $\phi$ and $\psi$ be learned to make these evolving impressions useful throughout a history?

\subsection{Learning to Form and Evoke Memory}
We have established how incoming contexts reshape the generator and how a question evokes evidence from its evolving impression. The remaining task is to learn $\omega=(\phi,\psi)$ so that these dynamics support both precise recall and effective use of recalled information. We introduce two complementary optimization signals: \textbf{(i) evidence supervision}, which teaches recall cues to reach relevant records as the memory evolves, and \textbf{(ii) downstream utility}, which teaches those cues to support successful task outcomes. Together, they connect the history-level objective in \Cref{eq:memory_objective} to the quality of retrieved evidence and its subsequent use. We begin with evidence supervision. For a question $q$ after step $t$, let $\mathbf{P}_{t,q}\subseteq\mathbf{D}_t$ denote its annotated positive evidence and $\mathbf{N}_{t,q}=\mathbf{D}_t\setminus\mathbf{P}_{t,q}$ its negative evidence. With temperature $\tau>0$ and score $s_{t,q}(d)=\boldsymbol{z}_{t,q}^{\top}\boldsymbol{e}_d/\tau$, the evidence loss is
\begin{equation}
\label{eq:memory_supervision}
\ell_{t,q}(\omega)
=-\frac{\log(|\mathbf{N}_{t,q}|+1)}{|\mathbf{P}_{t,q}|}
\sum_{d^+\in\mathbf{P}_{t,q}}
\log\frac{\exp\!\bigl(s_{t,q}(d^+)\bigr)}
{\exp\!\bigl(s_{t,q}(d^+)\bigr)
+\sum_{d^-\in\mathbf{N}_{t,q}}\exp\!\bigl(s_{t,q}(d^-)\bigr)},
\end{equation}
where $d^+$ and $d^-$ index positive and negative records, respectively. Each positive is scored against the negative evidence. We train with $\ell_{\mathrm{sup}}(\omega)=\ell_{\mathrm{new}}(\omega)+\ell_{\mathrm{replay}}(\omega)$, where $\ell_{\mathrm{new}}$ and $\ell_{\mathrm{replay}}$ average $\ell_{t,q}$ over original question events and replay events, respectively, averaging questions within each event first. Questions without positive evidence are excluded from the supervised loss and its averaging. Replayed questions use their latest available evidence annotations, teaching the evolving state to maintain access to previously useful information. Gradients propagate through the full sequence of writes, connecting future retrieval quality to the earlier decisions that formed the impression.

Building on this supervised generator, we optimize \textbf{downstream utility} through reinforcement learning (RL), which directly maximizes expected answer correctness. This outcome-level feedback teaches the generator to evoke evidence that enables successful use of memory, with policy gradients supplying a learning signal across non-differentiable retrieval and answer evaluation. Group-based RL with verifiable rewards (RLVR) in autoregressive language models draws multiple responses from a token distribution and compares their rewards~\citep{yu2025dapo}. Our embedding generator produces a deterministic $\boldsymbol{z}_{t,q}$ for a given question and memory state; repeated encoding yields the same retrieval direction, so applying this paradigm requires a sampling policy over recall cues. Following embedding-space RL~\citep{liu2026reler}, we instantiate that policy as a von Mises--Fisher (vMF) distribution on the unit sphere:
\begin{equation}
\label{eq:memory_vmf}
\pi_\omega(\boldsymbol{a}\mid q,\mathbf{S}_t)
=c_p(\kappa)\exp\!\bigl(\kappa\boldsymbol{z}_{t,q}^{\top}\boldsymbol{a}\bigr),
\qquad
c_p(\kappa)=\frac{\kappa^{p/2-1}}{(2\pi)^{p/2}\,\mathbf{I}_{p/2-1}(\kappa)},
\end{equation}
where $\boldsymbol{a}\in\mathbb{R}^{p}$ is a retrieval action with $\|\boldsymbol{a}\|_2=1$, $\pi_\omega$ is the retrieval policy, $c_p$ its normalizing factor, and $\mathbf{I}_\nu$ the modified Bessel function of the first kind of order $\nu$. The fixed concentration $\kappa>0$ controls exploration around the mean direction $\boldsymbol{z}_{t,q}$: larger values concentrate actions more closely around the current recall cue. We independently sample $n>1$ directions $\boldsymbol{a}_i\sim\pi_\omega(\cdot\mid q,\mathbf{S}_t)$, each replacing $\boldsymbol{z}_{t,q}$ in \Cref{eq:memory_overview} to produce evidence $\mathbf{R}_{t,q}^{(i)}$ and an answer with judged correctness $\rho_i=\rho(\boldsymbol{a}_i)\in\{0,1\}$. This reward gives the expected downstream utility its policy gradient:
\begin{equation}
\label{eq:memory_policy_gradient}
\nabla_\omega\mathbb{E}_{\boldsymbol{a}\sim\pi_\omega}[\rho(\boldsymbol{a})]
=\mathbb{E}_{\boldsymbol{a}\sim\pi_\omega}
\!\left[\rho(\boldsymbol{a})\nabla_\omega\log\pi_\omega(\boldsymbol{a}\mid q,\mathbf{S}_t)\right]
=\kappa\mathbb{E}_{\boldsymbol{a}\sim\pi_\omega}
\!\left[\rho(\boldsymbol{a})\mathbf{J}_{t,q}^{\top}\boldsymbol{a}\right],
\end{equation}
where $\rho(\boldsymbol{a})$ evaluates the answer supported by action $\boldsymbol{a}$, all expectations use the policy in \Cref{eq:memory_vmf}, and $\mathbf{J}_{t,q}=\partial\boldsymbol{z}_{t,q}/\partial\omega$ is the recall cue's Jacobian, including its dependence on preceding writes. The gradient reinforces directions whose retrieved evidence supports correct answers, assigning downstream utility to both the updater and the generator through the memory trajectory. We estimate it with a leave-one-out advantage~\citep{ahmadian2024reinforce}, yielding the refinement objective:
\begin{equation}
\label{eq:memory_utility}
\ell_{\mathrm{down}}(\omega)
=-\frac{\kappa}{n}\sum_{i=1}^{n}
\underbrace{\left(\rho_i-\frac{1}{n-1}\sum_{j\ne i}\rho_j\right)}_{\eta_i}
\boldsymbol{z}_{t,q}^{\top}\boldsymbol{a}_i
+\ell_{\mathrm{sup}}(\omega),
\end{equation}
where $\eta_i$ is the advantage of direction $i$ relative to the other sampled directions, and $\ell_{\mathrm{down}}$ combines the downstream policy loss with evidence supervision. Sampled actions and advantages are held fixed during differentiation. Dynamic sampling retains groups with varying rewards~\citep{yu2025dapo}. The two signals thus teach the updater to form impressions whose recall cues both locate useful evidence and support its effective use. At deployment, the learned parameters $\omega$ are fixed: incoming contexts update the episodic state through forward evaluation of $\mathbf{U}_\phi$, and questions evoke the deterministic cue $\boldsymbol{z}_{t,q}$. Offline learning thus equips the updater to turn the continuing stream in \Cref{eq:memory_stream} into useful changes in recall.

\section{Experiments}
\setcounter{topnumber}{4}
\setcounter{totalnumber}{6}
\setlength{\floatsep}{10pt plus 2pt minus 2pt}
\setlength{\textfloatsep}{12pt plus 2pt minus 2pt}
We evaluate \ourmethod{} through controlled comparisons and high-performance answer configurations (\Cref{sec:controlled_experiments,sec:high_performance_experiments}). We then test the components introduced in \Cref{sec:method}: how the writer $\mathbf F_\phi$ forms the memory state $\mathbf S_t$, how that state evolves the memory generator $\mathbf G_t$, and how questions evoke useful recall cues $\boldsymbol z_{t,q}$ (\Cref{sec:ablation_study,sec:sensitivity_analysis,sec:mechanism_analysis,sec:case_study}).

\subsection{Experimental Setup}
\paragraph{Benchmarks.}
We evaluate on two benchmark families: \textbf{\ding{110} Long-context retrieval and reasoning}, comprising QASPER~\citep{dasigi2021qasper}, PeerQA~\citep{baumgartner2025peerqa}, CovidQA~\citep{moller2020covidqa}, TopiOCQA~\citep{adlakha2022topiocqa}, MTRAG~\citep{katsis2025mtrag}, BEAM~\citep{tavakoli2026beam}, and MemoryAgentBench~\citep{hu2026memoryagentbench}; and \textbf{\ding{110} Personal memory benchmarks}, comprising LoCoMo~\citep{maharana2024locomo}, LongMemEval-S/M~\citep{wu2024longmemeval}, REALTALK~\citep{lee2025realtalk}, HaluMem~\citep{chen2026halumem}, MEME~\citep{jung2026meme}, SubtleMemory~\citep{wang2026subtlememory}, and DynamicMem~\citep{xie2026dynamicmem}.

\paragraph{Metrics.}
We report Recall@10 (R@10) and normalized discounted cumulative gain at rank 10 (N@10), expressed as percentages, with a macro-average across the six main retrieval benchmarks. Question-answering results report category-wise and overall accuracy. Paired diagnostic differences are expressed in percentage points (pp). Efficiency measurements separate context and query encoding time, peak GPU memory, and the retrieval budget associated with the best answer accuracy.

\paragraph{Baselines.}
We compare against \textbf{\ding{110} retrieval embedding models and pipelines}: All-MiniLM-L6-v2~\citep{allminilm}, Jina-v5-text-small~\citep{akram2026jina}, Multilingual-e5-large~\citep{wang2024e5}, BGE-M3~\citep{chen2024m3}, KaLM-Embedding-Gemma3~\citep{zhao2025kalm}, Qwen3-Embedding~\citep{zhang2025qwen3}, Nemotron-3-Embed-1B~\citep{nvidia2026nemotron3embed}, WeMM-Embedding-4B~\citep{zhou2026wemmembedding}, EvoEmbedding~\citep{nie2026evoembedding}, and Raw-RAG~\citep{bao2026rawrag}; and \textbf{\ding{110} memory harnesses}, including Mem0~\citep{chhikara2025mem0}, A-MEM~\citep{xu2025amem}, MemoryOS~\citep{kang2025memoryos}, LightMem~\citep{fang2025lightmem}, EverOS/EverMemOS~\citep{hu2026evermemos}, MemOS~\citep{li2025memos}, Hindsight~\citep{vectorize2026amb}, Zep/Graphiti~\citep{rasmussen2025zep}, Supermemory~\citep{supermemorySoftware}, Memobase~\citep{memobaseSoftware}, MemU~\citep{memuSoftware}, MemMachine~\citep{wang2026memmachine}, Memora~\citep{xia2026memora}, SimpleMem~\citep{liu2026simplemem}, EMem~\citep{zhou2025emem}, RecMem~\citep{dai2026recmem}, Nemori~\citep{nan2025nemori}, and MOSAIC~\citep{zhao2026mosaic}, alongside Full Context.

\paragraph{Evaluation configurations.}
We evaluate \ourmethod{} in three configurations. \textbf{(i) Naive RAG:} we retrieve the top-$k$ evidence once and supply it to the answer model, with $k$ specified for each setting. \textbf{(ii) Agentic RAG:} the answer model calls a \texttt{query} tool backed by \ourmethod{} for up to five retrieval rounds, then must submit its answer through \texttt{final\_answer}. \textbf{(iii) Memory-harness integration:} following EvoEmbedding~\citep{nie2026evoembedding}, we use \ourmethod{} to rerank candidates retrieved by the existing harness before answer generation.

\begin{table}[!h]
\centering
\caption{\textbf{Training-data statistics.} History lengths count writes in nonempty histories; positive-evidence statistics cover questions with nonempty evidence.}
\label{tab:training_data_statistics}
\scriptsize
\begin{tabular}{lr@{\hspace{2em}}lr}
\toprule
\textbf{Collection / positive evidence} & \textbf{Value} & \textbf{History length (writes)} & \textbf{Value} \\
\midrule
Episodes & 115,298 & Median & 10 \\
Annotated question instances & 358,486 & 90th percentile & 110 \\
History writes & $\approx$5.04M & 99th percentile & 531 \\
Questions with one positive & 59.4\% & Maximum & 13,972 \\
95th-percentile positive count & 4 & & \\
\bottomrule
\end{tabular}
\end{table}

\paragraph{Training configuration.}
We use Nemotron-3-Embed-1B~\citep{nvidia2026nemotron3embed} and WeMM-Embedding-4B~\citep{zhou2026wemmembedding} as the backbones of \ourmethod-1B and \ourmethod-4B, respectively.
Training combines sequential memory supervision and static retrieval examples, with collection statistics summarized in \Cref{tab:training_data_statistics}. Our training data come from MedMemoryBench~\citep{wang2026medmemorybench}, MemArena~\citep{zhang2026memarena}, Dyna-bAbI~\citep{tamari2022dynababi}, StreamingQA~\citep{liska2022streamingqa}, HotpotQA~\citep{yang2018hotpotqa}, and RULER~\citep{hsieh2024ruler}, along with additional data that we synthesize. Positives retain the original evidence granularity. Negatives are non-gold candidates from the visible history; external-corpus examples use a fixed sampled bank of up to 4,096 candidates per corpus, augmented with episode positives. Each positive is contrasted only with non-gold candidates. At eligible writes without a new question, we replay previously observed questions with probability 0.2, respecting evidence-validity intervals or retaining the latest observed label until superseded.

We calibrate the fixed vMF concentration to a target mean alignment of 0.8, giving $\kappa=4549.38$ for \ourmethod-1B and $\kappa=5687.1545$ for \ourmethod-4B, and sample $n=8$ retrieval directions per question. Binary answer-correctness rewards come from a frozen reader--judge pipeline. We optimize \Cref{eq:memory_utility} on-policy with leave-one-out advantages and DAPO-style dynamic filtering~\citep{yu2025dapo}, retaining 128 groups with varying rewards per update. RL refinement uses AdamW with a learning rate of $5\times10^{-6}$, weight decay of 0.01, gradient clipping at 1.0, an RL coefficient of 1.0, and 128 supervised events per update with 20\% replay.

\begin{table}[!t]
\centering
\caption{\textbf{Effectiveness of memory recall.} R@10 and N@10 (\%) evaluate the top-10 evidence segments against relevance annotations under LMEB~\citep{zhao2026lmeb}. Overall is the macro-average across the six benchmarks. Reference baseline scores come from EvoEmbedding~\citep{nie2026evoembedding}, with Nemotron-3-Embed-1B~\citep{nvidia2026nemotron3embed} and WeMM-Embedding-4B~\citep{zhou2026wemmembedding} additionally included.}
\label{tab:retrieve_topk_results}
\setlength{\tabcolsep}{2.4pt}
\resizebox{\textwidth}{!}{
\begin{tabular}{l c l | cccccc | c}
\toprule
 \textbf{Model} & \textbf{Size} & \textbf{Metric} & \textbf{LoCoMo} & \textbf{LongMemEval-S} & \textbf{REALTALK} & \textbf{QASPER} & \textbf{PeerQA} & \textbf{CovidQA} & \textbf{Overall} \\
\midrule

Jina-v5-text-small & 0.6B &R@10& 53.1 & 85.8 & 45.9 & 73.1 & 40.9 & 90.3 & 64.9 \\
Multilingual-e5-large & 0.6B & R@10
& 65.6 & 80.5 & 54.5 & 72.6 & 40.6 & 89.5 & 67.2 \\
BGE-M3 &0.57B & R@10
& 55.7 & 77.8 & 52.4 & 66.4 & 37.3 & 87.2 & 62.8 \\
KaLM-Embedding-Gemma3 &12B & R@10
& 58.4 & 93.0 & 54.9 & 73.8 & 44.7 & 93.0 & 69.6 \\
Qwen3-Embedding-0.6B &0.6B & R@10
& 46.8 & 84.7 & 46.4 & 69.7 & 37.1 & 91.6 & 62.7 \\
Qwen3-Embedding-4B &4B   & R@10
& 41.3 & 58.7 & 42.7 & 72.9 & 36.0 & 93.2 & 57.5 \\
Qwen3-Embedding-8B&8B   & R@10
& 49.6 & 87.9 & 50.4 & 70.5 & 41.2 & 93.9 & 65.6 \\
Nemotron-3-Embed-1B & 1B & R@10 & 75.7 & 88.6 & 62.9 & 78.0 & 45.4 & \textbf{96.8} & 74.6 \\
WeMM-Embedding-4B & 4B & R@10 & 79.6 & \underline{93.4} & 61.6 & 75.5 & \textbf{60.4} & 91.8 & \underline{77.1} \\
EvoEmbedding-0.8B & 0.8B & R@10 & 63.0 & 83.0 & 58.0 & 83.1 & 48.1 & 94.4 & 71.6 \\
EvoEmbedding-2B   & 2B   & R@10 & 74.1 & 90.6 & 60.7 & \textbf{87.0} & 51.8 & 95.0 & 76.5\\
EvoEmbedding-4B & 4B & R@10
& 76.3 & 91.7 & 62.6 & \underline{85.1} & 51.7 & 94.9 & \underline{77.1} \\
\rowcolor{ourrowbg}
\textbf{\ourmethod-1B} & 1B & R@10 & \underline{84.8} & 91.2 & \underline{65.2} & 78.6 & 42.9 & \underline{95.6} & 76.4 \\
\rowcolor{ourrowbg}
\textbf{\ourmethod-4B} & 4B & R@10 & \textbf{85.6} & \textbf{93.4} & \textbf{70.2} & 75.8 & \underline{58.4} & 90.9 & \textbf{79.1} \\

\midrule

Jina-v5-text-small &0.6B & N@10
& 39.4 & 74.6 & 36.9 & 50.7 & 30.3 & 73.0 & 50.8 \\
Multilingual-e5-large &0.6B & N@10
& 50.1 & 69.9 & 44.9 & 51.3 & 32.4 & 69.3 & 53.0 \\
BGE-M3 & 0.57B & N@10
& 41.8 & 65.6 & 42.0 & 44.2 & 28.2 & 65.1 & 47.8 \\
KaLM-Embedding-Gemma3 & 12B & N@10
& 42.8 & \textbf{81.4} & 44.4 & 51.5 & 32.5 & {78.1} & 55.1 \\
Qwen3-Embedding-0.6B & 0.6B & N@10
& 34.2 & 72.8 & 37.2 & 47.3 & 27.3 & 74.2 & 48.8 \\
Qwen3-Embedding-4B &4B   & N@10
& 29.9 & 47.1 & 34.5 & 50.2 & 27.2 & 76.7 & 44.3 \\
Qwen3-Embedding-8B & 8B   & N@10
& 36.4 & 77.6 & 41.2 & 47.4 & 30.1 & 79.4 & 52.0 \\
Nemotron-3-Embed-1B & 1B & N@10 & 60.2 & 70.2 & \underline{53.0} & 55.9 & 35.5 & \textbf{84.3} & 59.9 \\
WeMM-Embedding-4B & 4B & N@10 & 65.0 & 76.3 & 51.3 & 54.0 & \underline{45.0} & 73.5 & 60.8 \\
EvoEmbedding-0.8B &0.8B&N@10&48.8&66.7&45.3&61.7&38.0&75.6&56.0\\
EvoEmbedding-2B  &2B  & N@10&58.3&76.1&47.8&\underline{66.0}&38.6&79.1&61.0\\
EvoEmbedding-4B & 4B & N@10
& 61.7 & \underline{78.8} & 49.2 & \textbf{66.9} & 41.1 & 77.6 & \underline{62.6} \\
\rowcolor{ourrowbg}
\textbf{\ourmethod-1B} & 1B & N@10 & \underline{71.0} & 71.8 & 52.6 & 55.8 & 38.4 & \underline{82.1} & 62.0 \\
\rowcolor{ourrowbg}
\textbf{\ourmethod-4B} & 4B & N@10 & \textbf{71.5} & 76.7 & \textbf{59.1} & 54.0 & \textbf{50.9} & 72.8 & \textbf{64.2} \\

\bottomrule
\end{tabular}
 }
\end{table}

\subsection{Controlled Comparison}
\label{sec:controlled_experiments}
We fix answer and judge models within each comparison to isolate the contribution of memory: LoCoMo and LongMemEval-S use Qwen3-30B-A3B and GPT-4o-mini, while the other settings are specified alongside their results. We compare retrieval and question answering, examine integration into existing harnesses, and measure the cost of memory evolution.

\paragraph{Retrieval quality.}
\ourmethod{} uses the memory generator $\mathbf G_t$ to evoke a recall cue $\boldsymbol z_{t,q}$ and ranks evidence by $\boldsymbol z_{t,q}^{\top}\boldsymbol e_d$ in \Cref{eq:memory_overview}. Does this recall process improve access to relevant evidence? We evaluate it across six benchmarks with the top-10 retrieval cutoff (\Cref{tab:retrieve_topk_results}). The original Nemotron-3-Embed-1B provides a reference before adding the learned memory components; established embedding models test retrieval through independently encoded queries; EvoEmbedding provides a reference with evolving representations. We instantiate \ourmethod-1B and \ourmethod-4B to examine their effectiveness at both model scales, using the same benchmark relevance annotations. \ourmethod-1B reaches 76.4 R@10 and 62.0 N@10, exceeding the original Nemotron by 1.8 and 2.1 points. Its LoCoMo N@10 reaches 71.0, while \ourmethod-4B leads R@10 and N@10 on REALTALK among the compared retrievers. These results demonstrate that $\mathbf G_t$ evokes effective recall cues for retrieving conversational and document evidence.

\begin{table}[!t]
\centering
\scriptsize
\caption{\textbf{Utility of recalled evidence for LoCoMo question answering.} Accuracy (\%) is reported for each question type and overall. All methods use Qwen3-30B-A3B to answer and GPT-4o-mini to judge, following LightMem~\citep{fang2025lightmem}. Naive RAG supplies the top-8 retrieved segments; Full Context supplies the complete conversation history.}
\label{tab:locomo_results}
\begin{tabular}{l | cccc | c}
\toprule
\textbf{Method} & \textbf{Single-hop} & \textbf{Multi-hop} & \textbf{Temporal} & \textbf{Open-domain} & \textbf{Overall} \\
\midrule
Full Context & 87.4 & 69.9 & 51.7 & 57.3 & 74.9 \\
\midrule
\multicolumn{6}{l}{\textit{Agentic Memory Systems}} \\ \addlinespace[0.1cm]
Mem0      & 67.7 & 54.3 & 57.0 & 46.9 & 61.7 \\
A-MEM            & 67.9 & 57.5 & 27.7 & 43.8 & 56.1 \\
MemoryOS & 72.3 & 62.8 & 33.0 & 51.0 & 61.0 \\
LightMem         & 67.0 & 45.8 & 76.3 & 76.8 & 72.6 \\
\midrule
\multicolumn{6}{l}{\textit{NaiveRAG with various embedding models}} \\ \addlinespace[0.1cm]
all-MiniLM-L6-v2         & 29.8 & 20.9 & 40.6 & 49.0 & 39.1 \\
Qwen3-Embedding-8B        & 82.2 & 60.6 & 41.1 & 53.1 & 67.9 \\
KaLM-Embedding-Gemma3-12B  & 87.2 & {62.8} & 47.7 & 52.1 & 72.3 \\
EvoEmbedding-4B & 86.6 & 71.6 & {49.8} & {56.3} & 74.3 \\
\rowcolor{ourrowbg}
\textbf{\ourmethod-1B (Ours)} & 93.1 & 83.3 & 77.6 & 63.5 & 86.2 \\
\rowcolor{ourrowbg}
\textbf{\ourmethod-4B (Ours)} & 94.1 & 82.6 & 82.2 & 68.8 & 87.9 \\
\bottomrule
\end{tabular}
\end{table}

\begin{table}[!t]
\centering
\scriptsize
\caption{\textbf{Utility of recalled evidence across LongMemEval-S capabilities.} Accuracy (\%) covers temporal reasoning (Temp), multi-session reasoning (Multi), knowledge updates (Knowledge), single-session user facts (User), single-session assistant facts (Assistant), and single-session preferences (Preference). EvoEmbedding's reference baselines~\citep{nie2026evoembedding} use Qwen3-30B-A3B to answer and GPT-4o-mini to judge, following LightMem~\citep{fang2025lightmem}. Naive RAG supplies the top-8 segments; Full Context supplies the complete history.}
\label{tab:longmemeval_results}
\setlength{\tabcolsep}{3.5pt}
\begin{tabular}{l | cccccc | c}
\toprule
\textbf{Model} & \textbf{Temp} & \textbf{Multi} & \textbf{Knowledge}  & \textbf{User} & \textbf{Assistant} & \textbf{Preference} & \textbf{Overall} \\
\midrule
Full Context & 33.1 & 35.6 & 76.9 & 82.9 & 87.5 & 50.0 & 54.8 \\
\midrule
\multicolumn{6}{l}{\textit{Agentic Memory Systems}} \\ \addlinespace[0.1cm]
Mem0             & 41.9 & 28.1 & 28.6 & 55.3 & 26.1 & \textbf{81.8} & 39.5 \\
MemoryOS         & 28.6 & 36.8 & 61.5 & 72.9 & 92.9 & 33.3 & 49.6 \\
A-MEM            & 51.9 & 51.1 & 76.9 & 90.0 & 96.4 & 40.0 & 65.2 \\
LightMem         & 54.2 & 51.9 & 66.7 & 80.0 & 31.3 & \underline{80.0} & 70.2 \\
\midrule
\multicolumn{6}{l}{\textit{NaiveRAG with various embedding models}} \\ \addlinespace[0.1cm]
All-MiniLM-L6-v2     & 40.6 & 34.6 & 70.5 & 77.1 & 96.4 & 60.0 & 56.2 \\
Qwen3-Embedding-8B        & 57.9 & \underline{62.4} & 76.9 & 90.0 & \underline{98.2} & 63.3 & 71.4 \\
KaLM-Embedding-Gemma3-12B   & 60.9 & 58.6 & 80.8 & \underline{92.9} & \underline{98.2} & 73.3 & 72.8 \\
EvoEmbedding-4B & \underline{63.2} & \textbf{71.4} & \textbf{84.6} & \textbf{98.6} & \textbf{100.0} & 60.0 & \textbf{77.6} \\
\rowcolor{ourrowbg}
\textbf{\ourmethod-1B} & \underline{63.2} & \underline{62.4} & 74.4 & 90.0 & \underline{98.2} & 66.7 & 72.6 \\
\rowcolor{ourrowbg}
\textbf{\ourmethod-4B} & \textbf{69.2} & 57.1 & \underline{82.1} & \underline{92.9} & \underline{98.2} & 70.0 & \underline{74.6} \\
\bottomrule
\end{tabular}
\end{table}

\paragraph{Question-answering accuracy.}
In \ourmethod{}, the recalled evidence $\mathbf R_{t,q}$ supplies the information used to answer $q$. Does better recall also make that answer more accurate? We evaluate this downstream utility on LoCoMo and LongMemEval-S (\Cref{tab:locomo_results,tab:longmemeval_results}). \textit{Full Context} supplies the complete conversation history, testing direct use of all available information. \textit{Naive RAG} supplies the top-8 segments from an embedding retriever, testing selective evidence access; we compare the listed embedding baselines with \ourmethod-1B and \ourmethod-4B. The \textit{agentic memory systems} construct and retrieve their own memory entries, testing alternative ways to organize information before answering. Under the controlled LoCoMo protocol, all methods use Qwen3-30B-A3B to answer and GPT-4o-mini to judge, so changing memory retrieval tests the usefulness of the supplied evidence. \ourmethod-1B and \ourmethod-4B reach 86.2\% and 87.9\% overall accuracy, improving over EvoEmbedding-4B by 11.9 and 13.6 points. Multi-hop accuracy reaches 83.3\% and 82.6\%, and temporal accuracy reaches 77.6\% and 82.2\%. On LongMemEval-S, overall accuracy reaches 72.6\% and 74.6\%; temporal accuracy reaches 63.2\% and 69.2\%, and \ourmethod-1B reaches 66.7\% on preferences. The evidence evoked by $\mathbf G_t$ therefore supports effective reasoning and use of persistent user information.

\begin{table}[!t]
\centering
\scriptsize
\caption{\textbf{MEME and MemoryAgentBench with DeepSeek-V4-Flash.} Baseline scores (\%) and evaluation settings are reproduced from \citet[Table~4]{bao2026rawrag}. MEME uses 100 episodes with 32K distractor tokens and 1,188 phase-specific questions; Overall is the macro-average over exact recall (ER), aggregation (Agg), tracking (Tr), deletion (Del), cascade (Cas), and absence (Abs), with official before/after scoring. MemoryAgentBench uses 2,071 questions from 14 sources; Overall averages the four capability macros: accurate retrieval (AR), test-time learning (TTL), long-range understanding (LRU), and conflict resolution (CR). Both use DeepSeek-V4-Flash for answering and GPT-4o-2024-11-20 for LLM judging, with native task metrics on MemoryAgentBench.}
\label{tab:meme_memoryagentbench}
\setlength{\tabcolsep}{2pt}
\renewcommand{\arraystretch}{1.05}
\begin{tabular}{@{}lcccccccccccc@{}}
\toprule
\multirow{2}{*}{\textbf{Method}} & \multicolumn{7}{c}{\textbf{MEME}~\citep{jung2026meme}} & \multicolumn{5}{c}{\textbf{MemoryAgentBench}~\citep{hu2026memoryagentbench}} \\
\cmidrule(lr){2-8}\cmidrule(lr){9-13}
& \textbf{ER} & \textbf{Agg} & \textbf{Tr} & \textbf{Del} & \textbf{Cas} & \textbf{Abs} & \textbf{Overall} & \textbf{AR} & \textbf{TTL} & \textbf{LRU} & \textbf{CR} & \textbf{Overall} \\
\midrule
Full Context & \underline{97.00} & \textbf{59.00} & \textbf{88.00} & 63.00 & \textbf{48.17} & \textbf{23.85} & \textbf{63.17} & -- & -- & -- & -- & -- \\
\midrule
MemU \citep{memuSoftware} & 50.00 & 9.00 & 23.00 & 17.00 & 3.05 & 10.77 & 18.80 & 62.12 & 7.13 & 22.82 & 21.00 & 28.27 \\
EverMemOS \citep{hu2026evermemos} & 44.00 & 4.00 & 71.00 & 22.00 & 5.49 & 16.92 & 27.24 & 52.85 & 51.02 & 32.29 & 34.00 & 42.54 \\
MemOS \citep{li2025memos} & 77.00 & 29.00 & 33.00 & 24.00 & 6.71 & 17.69 & 31.23 & 56.68 & 49.27 & 32.44 & 11.50 & 37.47 \\
Mem0 \citep{chhikara2025mem0} & 85.00 & 13.00 & 57.00 & 22.00 & 4.27 & 17.69 & 33.16 & 62.92 & 48.70 & 21.19 & 35.00 & 41.95 \\
EMem \citep{zhou2025emem} & 48.00 & \underline{36.00} & \underline{87.00} & 38.00 & 6.10 & 15.38 & 38.41 & 63.62 & 49.72 & 16.53 & 28.50 & 39.59 \\
MemMachine \citep{wang2026memmachine} & \textbf{100.00} & 11.00 & 85.00 & 48.00 & 7.32 & 16.92 & 44.71 & 70.08 & 27.02 & \textbf{44.09} & 27.00 & 42.05 \\
Memora \citep{xia2026memora} & 92.00 & 2.00 & 57.00 & 38.00 & 9.15 & 20.00 & 36.36 & 75.05 & 50.72 & 31.76 & 34.00 & 47.88 \\
RAW-RAG \citep{bao2026rawrag} & \textbf{100.00} & 21.00 & \underline{87.00} & 29.00 & 3.66 & 18.46 & 43.19 & 75.78 & 50.39 & 33.48 & \underline{54.00} & 53.41 \\
\midrule
\rowcolor{ourrowbg}
\textbf{\ourmethod-1B} & 87.00 & 12.00 & 71.00 & \underline{70.00} & 14.63 & \underline{23.08} & 46.29 & \underline{85.62} & \underline{53.59} & 40.03 & \textbf{54.50} & \underline{58.43} \\
\rowcolor{ourrowbg}
\textbf{\ourmethod-4B} & 91.00 & 21.00 & 76.00 & \textbf{76.00} & \underline{18.29} & \textbf{23.85} & \underline{51.02} & \textbf{88.13} & \textbf{55.88} & \underline{41.34} & 52.00 & \textbf{59.34} \\
\bottomrule
\end{tabular}
\end{table}

\paragraph{Tracking evolving memory.}
\ourmethod{} continually revises $\mathbf S_t$ as experience accumulates. Does this evolving state support changing memory requirements and broader agent capabilities? We evaluate MEME and MemoryAgentBench with DeepSeek-V4-Flash as the shared answer model and GPT-4o-2024-11-20 for LLM judging (\Cref{tab:meme_memoryagentbench}). MEME tests recall as records are updated or deleted; MemoryAgentBench additionally probes test-time learning, long-range understanding, and conflict resolution. \ourmethod-4B reaches 51.02\% on MEME, exceeding MemMachine's 44.71\%, the strongest compared memory-system baseline, and achieves 76.00\% on deletion. On MemoryAgentBench, \ourmethod-1B and \ourmethod-4B score 58.43\% and 59.34\%, above RAW-RAG's 53.41\%. These results show that the evolving memory generator supports both changing information and diverse memory-dependent tasks.

\begin{figure}[!t]
\centering
\includegraphics[width=\textwidth]{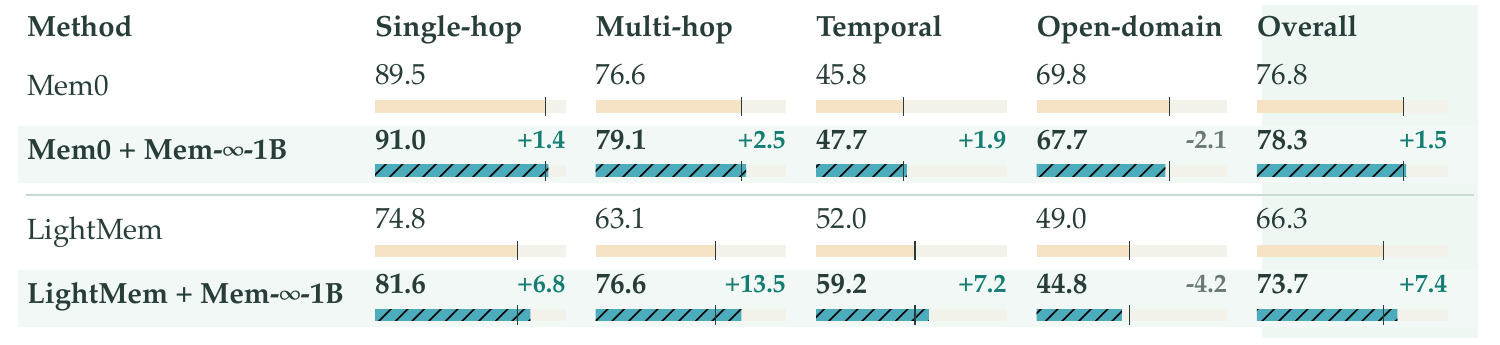}
\caption{\textbf{Reranking with \ourmethod-1B in Mem0 and LightMem.} LoCoMo accuracy (\%). All configurations use Qwen3-30B-A3B for execution and answering, and GPT-4o-mini for judging. Both integrations use \ourmethod-1B to rerank retrieved memories; signed values show percentage-point changes from each system's baseline.}
\label{fig:lightmem_integration}
\end{figure}

\paragraph{Empowering memory harnesses.}
\ourmethod{} already delivers strong answers with naive RAG. Can its learned recall also strengthen mainstream memory harnesses with their own memory organization and retrieval workflows? We integrate \ourmethod-1B into Mem0~\citep{chhikara2025mem0} and LightMem~\citep{fang2025lightmem} to rerank retrieved memories, comparing each harness with and without this step (\Cref{fig:lightmem_integration}). All configurations use Qwen3-30B-A3B for execution and answering, and GPT-4o-mini for judging. Reranking raises LoCoMo accuracy from 76.8\% to 78.3\% for Mem0 and from 66.3\% to 73.7\% for LightMem, with multi-hop gains of 2.5 and 13.5 percentage points, respectively. Learned recall thus complements existing memory workflows by improving the evidence they supply to the answer model.

\begin{figure}[!t]
\centering
\includegraphics[width=\textwidth]{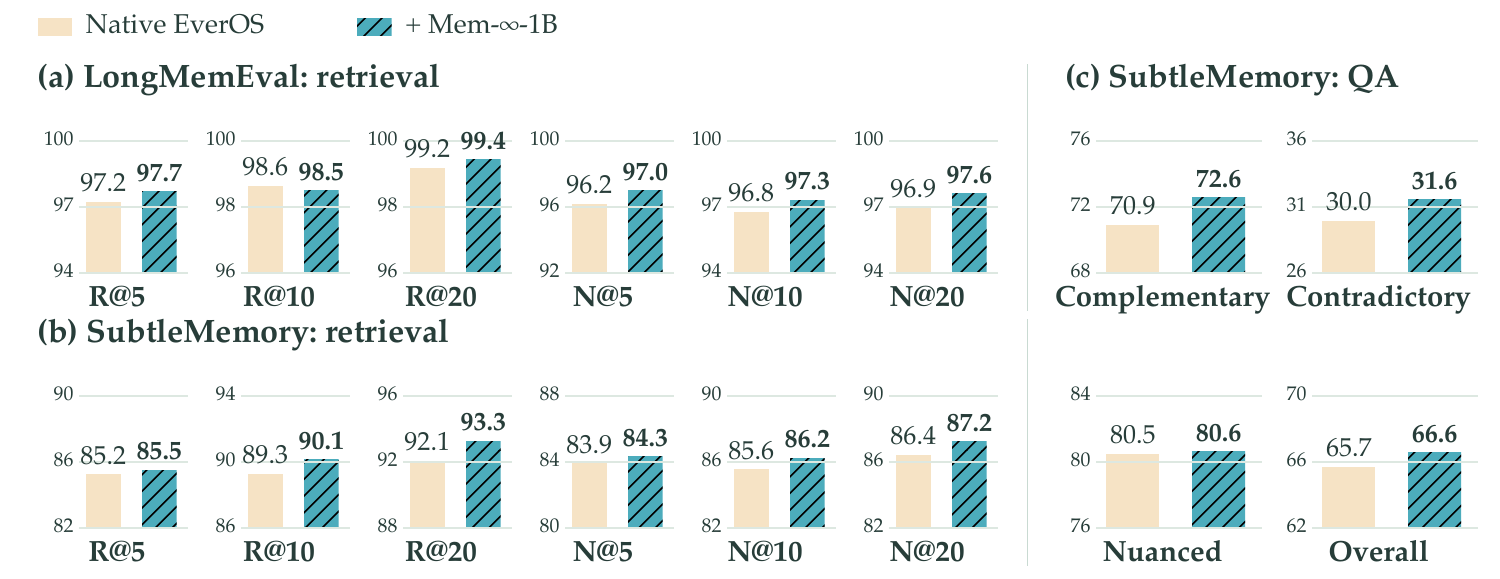}
\caption{\textbf{Reranking with \ourmethod-1B in EverOS.} Native RRF versus \ourmethod-1B: (a--b) session-level Recall/nDCG at $k=5,10,20$ on LongMemEval (500 questions) and SubtleMemory (1,522); (c) SubtleMemory QA accuracy (\%). Both use the same Qwen3-Embedding-4B index and 20-episode answer context, with Qwen3.6-35B-A3B for memory decisions and answering, and Qwen3.8-27B for judging under native evaluation protocols (thinking disabled). Each subplot has its own labeled y-axis range.}
\label{fig:everos_integration}
\end{figure}

\paragraph{Refining retrieval in EverOS.}
The recall cue $\boldsymbol z_{t,q}$ can also rank candidates produced by a more elaborate retrieval pipeline. Does it still help when a harness combines sparse search, dense retrieval, and multiple search rounds? We compare native reciprocal rank fusion (RRF) with \ourmethod-1B reranking in EverOS~\citep{hu2026evermemos}, holding candidate generation, the 20-episode context budget, answer model, and judge fixed (\Cref{fig:everos_integration}). EverOS retrieves through its Qwen3-Embedding-4B index and sparse search; \ourmethod-1B re-encodes candidate texts with its own fixed encoder $\mathbf E_{\theta_0}$ before scoring them against $\boldsymbol z_{t,q}$. Across LongMemEval and SubtleMemory~\citep{wang2026subtlememory}, nDCG improves at all three retrieval depths; SubtleMemory Recall@20 rises from 92.1\% to 93.3\%, and QA accuracy from 65.7\% to 66.6\%. These gains show that learned recall improves evidence selection even within an established hybrid retrieval pipeline.

\begin{table}[!t]
\centering
\caption{\textbf{Time and memory cost of context and query encoding.} EvoEmbedding's reference measurements~\citep{nie2026evoembedding} use context encoding batch size 16 on a server with eight NVIDIA H800 GPUs. We report average context and query encoding time (s), peak GPU memory (GB), and each model's best LongMemEval-S accuracy (\%) with its retrieval budget $k$. The top-$k$ segments are passed to Qwen3-30B-A3B for answering; GPT-4o-mini judges correctness.}
\label{tab:inference_efficiency}
\renewcommand{\arraystretch}{1.2}
\setlength{\tabcolsep}{4pt}
\scriptsize
\begin{tabular}{lccccccc}
\toprule
\multirow{2}{*}{\textbf{Model}} & \multirow{2}{*}{\textbf{Size}} & \multicolumn{3}{c}{\textbf{Encoding Time (s) $\downarrow$}} & \multirow{2}{*}{\shortstack{\textbf{Peak VRAM}\\\textbf{(GB)} $\downarrow$}} & \multicolumn{2}{c}{\textbf{Best Performance}} \\
\cmidrule(lr){3-5} \cmidrule(lr){7-8}
 & & \shortstack{\textbf{Context}\\\textbf{(Avg.)}} & \shortstack{\textbf{S Update}\\\textbf{(s; \% of Context)}} & \shortstack{\textbf{Query}\\\textbf{(Avg.)}} & & \textbf{Top-$k$} & \shortstack{\textbf{Accuracy (\%)}\\$\uparrow$} \\
\midrule
Qwen3-Embedding-4B & 4B & \textbf{3.80} & -- & \textbf{0.026} & 32.3 & $k=16$ & 70.0 \\
Qwen3-Embedding-8B & 8B & 5.52 & -- & 0.027 & 43.1 & $k=16$ & 73.2 \\
KaLM-Embedding-Gemma3 & 12B & 9.89 & -- & 0.034 & 69.3 & $k=4$ & 72.8 \\
EvoEmbedding & 4B & 22.08 & -- & 0.065 & \textbf{20.9} & \textbf{$k=8$} & \textbf{77.6} \\
\rowcolor{ourrowbg}
\textbf{\ourmethod-1B} & 1B & 5.51 & 0.0762 (1.38\%) & 0.0135 & 6.0 &$k=8$  & 72.6 \\
\rowcolor{ourrowbg}
\textbf{\ourmethod-4B} & 4B & 13.65 & 0.0599 (0.44\%) & 0.0395 & 17.9 & $k=8$ &  74.6\\
\bottomrule
\end{tabular}
\end{table}

\paragraph{Cost of memory evolution.}
\ourmethod-1B reaches 72.6\% LongMemEval-S accuracy versus Qwen3-Embedding-4B's 70.0\%, while reducing peak GPU memory from 32.3 to 6.0 GB and query encoding time from 0.026 to 0.0135 seconds (\Cref{tab:inference_efficiency}). \ourmethod-4B reaches 74.6\% versus Qwen3-Embedding-8B's 73.2\%, using 17.9 rather than 43.1 GB of peak memory. Updating $\mathbf S_t$ costs only 0.0762 and 0.0599 seconds for \ourmethod-1B and \ourmethod-4B, accounting for 1.38\% and 0.44\% of context processing, respectively. Memory evolution therefore adds little computational cost while supporting accurate recall with a compact model.

\subsection{High-Performance Experiments}
\label{sec:high_performance_experiments}
Having isolated memory quality under controlled settings, we now compare against memory systems' strongest reported results, retaining their original answer models, judges, and evaluation protocols. We examine how far \ourmethod{} can go with naive RAG, simple multi-turn agentic RAG, and integration into an existing memory harness.

\begin{table}[!t]
\centering
\scriptsize
\caption{\textbf{Utility of recalled evidence with strong answer models on LoCoMo.} Reported accuracy (\%) is organized by memory system and answer model. Each source's original judge model and evaluation prompts are used. For \ourmethod{}, GPT-4o-mini judges answers using the Mem0 prompt. Additional GPT-4.1-Mini baseline scores are reproduced from \citet[Table~3]{bao2026rawrag}.}
\label{tab:locomo_sota}
\setlength{\tabcolsep}{2.4pt}
\renewcommand{\arraystretch}{0.9}
\begin{tabular}{@{}l l ccccc@{}}
\toprule
\textbf{Method} & \textbf{Answer Model} & \textbf{Single-hop} & \textbf{Multi-hop} & \textbf{Temporal} & \textbf{Open-domain} & \textbf{Overall} \\
\midrule
Zep \citep{zep2026benchmarks} & GPT-5.4 & -- & -- & -- & -- & 94.7 \\
\addlinespace[2pt]
Mnemis \citep{tang2026mnemis} & GPT-4.1-Mini & \textbf{97.1} & 92.9 & 90.7 & 79.2 & 93.9 \\
\addlinespace[2pt]
EverMemOS \citep{hu2026evermemos} & GPT-4.1-Mini & \underline{96.7} & 91.8 & 89.7 & 76.0 & 93.1 \\
\addlinespace[2pt]
MemU \citep{tang2026mnemis} & -- & 94.9 & 88.3 & 92.5 & 77.1 & 92.1 \\
\addlinespace[2pt]
MemMachine \citep{wang2026memmachine} & GPT-4.1-Mini & 95.1 & 88.3 & 91.6 & 71.9 & 91.7 \\
\addlinespace[2pt]
Memoose \citep{ngo2026memoose} & Claude Haiku 4.5 & 93.5 & 88.7 & 89.7 & 70.8 & 90.4 \\
\addlinespace[2pt]
APEX-MEM \citep{banerjee2026apexmem} & GPT-5 & 89.9 & 86.3 & 90.6 & \textbf{91.7} & 89.5 \\
\addlinespace[2pt]
MRAgent \citep{ji2026mragent} & Claude Sonnet 4.5 & 91.1 & 90.2 & 85.3 & 71.6 & 88.3 \\
\addlinespace[2pt]
Memora \citep{xia2026memora} & GPT-4.1-Mini & 91.8 & 78.7 & 86.6 & 59.4 & 86.3 \\
\addlinespace[2pt]
Mnemo \citep{inforge2026mnemo} & Claude Sonnet 4.6 & -- & -- & -- & -- & 82.1 \\
\addlinespace[2pt]
HivemindOS \citep{hivemindos2026benchmarks} & GPT-5.4-Mini & 76.1 & 75.2 & 82.6 & 65.6 & 76.6 \\

\addlinespace[2pt]
EMem \citep{zhou2025emem} & GPT-4.1-Mini & 89.7 & 79.0 & 80.0 & 65.2 & 84.2 \\
\addlinespace[2pt]
SimpleMem \citep{liu2026simplemem} & GPT-4.1-Mini & 88.2 & 79.6 & 78.8 & 76.0 & 83.9 \\
\addlinespace[2pt]
RecMem \citep{dai2026recmem} & GPT-4.1-Mini & 86.9 & 78.4 & 75.4 & 57.3 & 81.1 \\
\addlinespace[2pt]
MemOS \citep{li2025memos} & GPT-4.1-Mini & 85.4 & 79.4 & 75.1 & 64.6 & 80.8 \\
\addlinespace[2pt]
Nemori \citep{nan2025nemori} & GPT-4.1-Mini & 84.9 & 75.1 & 77.6 & 51.0 & 79.4 \\
\addlinespace[2pt]
A-MEM \citep{xu2025amem} & GPT-4.1-Mini & 73.3 & 59.9 & 72.9 & 42.7 & 68.8 \\
\addlinespace[2pt]
MemoryOS \citep{kang2025memoryos} & GPT-4.1-Mini & 77.1 & 66.3 & 47.7 & 55.2 & 67.6 \\
\addlinespace[2pt]
Mem0 \citep{chhikara2025mem0} & GPT-4.1-Mini & 69.0 & 61.7 & 58.3 & 50.0 & 64.2 \\

\midrule

\rowcolor{ourrowbg}
\textbf{\ourmethod-1B} & DeepSeek-V4.1-Flash & \underline{96.7} & \textbf{95.7} & \underline{94.4} & 78.1 & \underline{94.9} \\
\rowcolor{ourrowbg}
\textbf{\ourmethod-1B} & GPT-4.1-Mini & 96.0 & 94.7 & 93.2 & \underline{82.3} & 94.3 \\
\rowcolor{ourrowbg}
\textbf{\ourmethod-4B} & DeepSeek-V4.1-Flash & \underline{96.7} & \underline{95.0} & \textbf{95.6} & 78.1 & \textbf{95.0} \\
\rowcolor{ourrowbg}
\textbf{\ourmethod-4B} & GPT-4.1-Mini & 95.6 & 94.3 & 93.8 & 81.3 & 94.1 \\

\bottomrule
\end{tabular}
\end{table}

\paragraph{Naive and agentic RAG.}
The memory generator $\mathbf G_t$ supports both one-shot retrieval and repeated queries from an answer model. How far can these simple workflows go against established memory harnesses? With naive RAG and DeepSeek-V4.1-Flash, \ourmethod-1B and \ourmethod-4B reach 94.9\% and 95.0\% LoCoMo accuracy, exceeding Zep's reported 94.7\% (\Cref{tab:locomo_sota}). On BEAM-1M, \ourmethod-4B reaches 76.0\% with naive RAG and 77.0\% with agentic RAG, compared with Hindsight's 73.9\%; at 10M, agentic retrieval raises its score from 59.4\% to 61.2\% (\Cref{tab:beam_results}). These results show that learned memory recall supports competitive long-history question answering through simple retrieval workflows, surpassing elaborate memory harnesses on LoCoMo and BEAM-1M.

\begin{table}[!t]
\centering
\scriptsize
\caption{\textbf{Scalability of memory recall across BEAM history lengths.} Scores (\%) across context scales are grouped by evaluation source, with answer and judge models specified. All \ourmethod{} entries report avg@3. OmniMemEval~\citep{memtensor2026omnimemeval} uses \texttt{gpt-4.1-mini-2025-04-14} for answering and \texttt{gpt-4o-mini-2024-07-18} for judging, reporting mean official nugget scores on the full 100K (400 questions) and 10M (200 questions) splits. Tablet 2 averages five runs over 700 questions at 1M, with a 95\% question-bootstrap interval of $[64.8, 70.2]$. TrueMemory reports three runs at 1M; $^\dagger$ denotes its single-run preliminary result at 10M.}
\label{tab:beam_results}
\setlength{\tabcolsep}{2.5pt}
\renewcommand{\arraystretch}{0.75}
\begin{adjustbox}{max width=\textwidth}
\begin{tabular}{@{}l l l l cccc@{}}
\toprule
\textbf{Method} & \textbf{Variant} & \textbf{Answer Model} & \textbf{Judge Model} & \textbf{100K} & \textbf{500K} & \textbf{1M} & \textbf{10M} \\
\midrule
\multicolumn{8}{l}{\textit{Published configurations}} \\
\addlinespace[2pt]
LIGHT \citep{tavakoli2026beam} & - & Llama-4-Maverick-FP8 & GPT-4.1-Mini & 35.8 & 35.9 & 33.6 & 26.6 \\
\addlinespace[2pt]
RAG \citep{tavakoli2026beam} & - & Llama-4-Maverick-FP8 & GPT-4.1-Mini & 32.3 & 33.0 & 30.7 & 24.9 \\
\addlinespace[2pt]
Hindsight \citep{vectorize2026amb} & single-query & Gemini 3.1-Pro-Preview & Gemini-2.5-Flash & 73.4 & 71.1 & 73.9 & 64.1 \\
\addlinespace[2pt]
AutoMem \citep{automem2026benchmarks} & v0.16.0 & Gemini 3.1-Pro-Preview & Gemini-2.5-Flash & 67.5 & 65.6 & 63.8 & 57.4 \\
\addlinespace[2pt]
Honcho \citep{vectorize2026amb} & - & Claude Haiku 4.5 & Claude Sonnet 4.5 & 63.0 & 64.9 & 63.1 & 40.6 \\
\addlinespace[2pt]
Mem0 \citep{mem02026benchmarks} & v3, Top-200 & GPT-5 & GPT-5 & -- & -- & 64.1 & 48.6 \\
\addlinespace[2pt]
Mem0 \citep{mem02026benchmarks} & v3, Top-50 & GPT-5 & GPT-5 & -- & -- & 60.4 & 41.3 \\
\addlinespace[2pt]
TrueMemory \citep{adler2026truememory} & Pro & GPT-4.1-Mini & GPT-4o-Mini & -- & -- & 76.6 & 65.0$^\dagger$ \\
\addlinespace[2pt]
Tablet 2 \citep{kim2026tablet2} & re-ask $=3$ & Claude Opus 5 & GPT-4.1-Mini & -- & -- & 67.5 & -- \\
\midrule
\multicolumn{8}{l}{\textit{OmniMemEval: shared evaluation protocol}} \\
\addlinespace[2pt]
Hindsight & -- & GPT-4.1-Mini & GPT-4o-Mini & 70.2 & -- & -- & 59.8 \\
Mem0 & -- & GPT-4.1-Mini & GPT-4o-Mini & 70.4 & -- & -- & 43.3 \\
Zep / Graphiti & -- & GPT-4.1-Mini & GPT-4o-Mini & 68.7 & -- & -- & 56.1 \\
Viking & -- & GPT-4.1-Mini & GPT-4o-Mini & 70.8 & -- & -- & 58.1 \\
MemOS & -- & GPT-4.1-Mini & GPT-4o-Mini & 66.9 & -- & -- & 56.8 \\
Letta & -- & GPT-4.1-Mini & GPT-4o-Mini & 69.2 & -- & -- & 52.3 \\
Cognee & -- & GPT-4.1-Mini & GPT-4o-Mini & 59.3 & -- & -- & 56.0 \\
Supermemory & -- & GPT-4.1-Mini & GPT-4o-Mini & 66.0 & -- & -- & 52.5 \\
mem9 & -- & GPT-4.1-Mini & GPT-4o-Mini & 65.8 & -- & -- & 57.3 \\
MemMachine & -- & GPT-4.1-Mini & GPT-4o-Mini & 64.8 & -- & -- & 51.9 \\
\midrule
\multicolumn{8}{l}{\textit{\ourmethod{} configurations}} \\
\addlinespace[2pt]
\rowcolor{ourrowbg}
\textbf{\ourmethod-1B (Naive RAG)} & - & DeepSeek-V4-Flash & GPT-4o-Mini & 73.3 & 74.6 & 75.6 & 57.2\\
\rowcolor{ourrowbg}\textbf{\ourmethod-4B (Naive RAG)} & - & DeepSeek-V4-Flash & GPT-4o-Mini & 73.5 & 74.9 & 76.0 & 59.4 \\
\rowcolor{ourrowbg}\textbf{\ourmethod-4B (Naive RAG)} & - & GPT-4.1-Mini & GPT-4o-Mini &  70.2 & 69.4 & 66.8 & 53.0 \\
\rowcolor{ourrowbg}
\textbf{\ourmethod-1B (Agentic RAG)} & - & DeepSeek-V4-Flash & GPT-4o-Mini & 75.0 & 75.2 & 76.0 & 59.0\\
\rowcolor{ourrowbg}\textbf{\ourmethod-4B (Agentic RAG)} & - & DeepSeek-V4-Flash & GPT-4o-Mini & 77.4 & 74.9 & 77.0 & 61.2 \\
\bottomrule
\end{tabular}
\end{adjustbox}
\end{table}

\begin{table}[!t]
\centering
\scriptsize
\caption{\textbf{Question answering on HaluMem-Medium~\citep{chen2026halumem}.} C, H, and O denote correctness, hallucination, and omission (\%). Results and model settings follow the cited papers and repositories; variant names identify the reported configurations. Some baseline C/H/O totals (e.g., MemAgent and Mem-T) do not sum to 100\%; these values are reproduced from the cited papers. The six original HaluMem baselines use GPT-4o for both answer generation and judging~\citep[Section~6.1]{chen2026halumem}. A dash denotes an unspecified or unconfirmed model. Best results are bold and second-best results are underlined.}
\label{tab:halumem_medium_qa}
\setlength{\tabcolsep}{3pt}
\renewcommand{\arraystretch}{1.05}
\begin{tabular}{@{}lllccc@{}}
\toprule
\textbf{Method} & \textbf{Answer Model} & \textbf{Judge Model} & \textbf{C} $\uparrow$ & \textbf{H} $\downarrow$ & \textbf{O} $\downarrow$ \\
\midrule
MemOS \citep{li2025memos} & GPT-4o & GPT-4o & 67.23 & 15.17 & 17.59 \\
Mem0 \citep{chhikara2025mem0} & GPT-4o & GPT-4o & 53.02 & 19.17 & 27.81 \\
Mem0-Graph \citep{chhikara2025mem0} & GPT-4o & GPT-4o & 54.66 & 19.28 & 26.06 \\
Zep \citep{rasmussen2025zep} & GPT-4o & GPT-4o & 55.47 & 21.92 & 22.62 \\
Supermemory \citep{supermemorySoftware} & GPT-4o & GPT-4o & 54.07 & 22.24 & 23.69 \\
Memobase \citep{memobaseSoftware} & GPT-4o & GPT-4o & 35.33 & 29.97 & 34.71 \\
MOSAIC \citep{zhao2026mosaic} & -- & -- & 73.10 & 10.17 & 16.74 \\
\addlinespace[2pt]
ProMem v2 \citep{yang2026promem} & -- & GPT-4o & 63.43 & 17.43 & 19.14 \\
MemGuard \citep{ha2026memguard} & GPT-4.1-mini & GPT-4.1 & 59.50 & 16.32 & 24.17 \\
MemGuard (2-hop) \citep{ha2026memguard} & GPT-4.1-mini & GPT-4.1 & 58.26 & 16.61 & 25.12 \\
MemGuard (20\% subset) \citep{ha2026memguard} & GPT-4o & GPT-4.1 & 63.37 & 16.93 & 19.70 \\
\addlinespace[2pt]
MemReader-0.6B \citep{kang2026memreader} & GPT-4.1-mini & GPT-4.1-mini & 59.48 & 28.38 & 12.14 \\
MemReader-4B-SFT \citep{kang2026memreader} & GPT-4.1-mini & GPT-4.1-mini & 56.30 & 28.44 & 15.26 \\
MemReader-4B-GRPO \citep{kang2026memreader} & GPT-4.1-mini & GPT-4.1-mini & 56.99 & 28.67 & 14.34 \\
\addlinespace[2pt]
Mem-T \citep{yang2026trustmem} & -- & -- & 59.43 & 26.11 & 13.98 \\
MemAgent \citep{yang2026trustmem} & -- & -- & 42.11 & 28.70 & 28.12 \\
AtomMem \citep{yang2026trustmem} & -- & -- & 31.27 & \textbf{5.56} & 64.00 \\
\addlinespace[2pt]
MemOS + SAGE \citep{wang2026sage} & GPT-4o & GPT-4o & 69.65 & 13.07 & 17.27 \\
MemOS + SAGE (+1 round) \citep{wang2026sage} & GPT-4o & GPT-4o & 70.61 & 11.48 & 17.91 \\
Memobase + SAGE \citep{wang2026sage} & GPT-4o & GPT-4o & 50.43 & 21.97 & 27.60 \\
Memobase + SAGE (+1 round) \citep{wang2026sage} & GPT-4o & GPT-4o & 55.84 & 20.40 & 23.76 \\
\addlinespace[2pt]
SAGE (0-shot) \citep{wang2026sagev1} & -- & -- & 30.14 & 33.68 & 36.17 \\
SAGE (trained) \citep{wang2026sagev1} & -- & -- & 38.26 & 28.73 & 33.01 \\
SAGE (+1 round) \citep{wang2026sagev1} & -- & -- & 42.91 & 26.64 & 30.45 \\
\addlinespace[2pt]
smrti \citep{smrtiSoftware} & Gemini-3.7-Flash & Gemini-3.7-Flash & 51.70 & 39.40 & 8.90 \\
\addlinespace[2pt]
Verimem (Strict ON) \citep{verimemBenchmarks} & -- & Claude & 43.30 & 16.70 & 40.00 \\
Verimem (Strict OFF) \citep{verimemBenchmarks} & -- & Claude & 53.30 & 23.30 & 23.30 \\
Verimem (gating OFF) \citep{verimemBenchmarks} & -- & Claude CLI & 31.20 & 18.80 & 50.00 \\
Verimem (gating ON) \citep{verimemBenchmarks} & -- & Claude CLI & 31.20 & 12.50 & 56.20 \\
\midrule
\rowcolor{ourrowbg}
\textbf{\ourmethod-1B (Naive RAG)} & DeepSeek-V4-Flash & GPT-4o-Mini & 81.31 & 16.33 & \underline{2.37} \\
\rowcolor{ourrowbg}
\textbf{\ourmethod-4B (Naive RAG)} & DeepSeek-V4-Flash & GPT-4o-Mini & \underline{81.63} & 16.12 & \textbf{2.25} \\
\rowcolor{ourrowbg}
\textbf{\ourmethod-1B + EverOS} & DeepSeek-V4-Flash & GPT-4o-Mini & \textbf{87.80} & \underline{6.78} & 5.42 \\
\bottomrule
\end{tabular}
\end{table}

\paragraph{Combining with memory harnesses.}
Can the strong recall of \ourmethod{} further improve a harness that already organizes memories? On HaluMem-Medium, naive RAG with \ourmethod-1B and \ourmethod-4B reaches 81.31\% and 81.63\% correctness, above MOSAIC's 73.10\% (\Cref{tab:halumem_medium_qa}). Combining \ourmethod-1B with EverOS raises correctness to 87.80\%, a further 6.49-point gain, while reducing hallucination from 16.33\% to 6.78\%. Learned recall and an established memory harness thus work together to produce more accurate memory-grounded answers.

\begin{table}[!t]
\centering
\scriptsize
\caption{\textbf{Training-loss ablation of \ourmethod-1B.} nDCG and Recall are evaluated on LoCoMo. LoCoMo ACC denotes answer accuracy; MEME Overall is the overall MEME score. All scores are percentages.}
\label{tab:training_loss_ablation}
\setlength{\tabcolsep}{2pt}
\renewcommand{\arraystretch}{1.1}
\begin{tabular}{@{}lcccccccccc@{}}
\toprule
\multirow{2}{*}{\textbf{Training}} & \multicolumn{4}{c}{\textbf{nDCG} $\uparrow$} & \multicolumn{4}{c}{\textbf{Recall} $\uparrow$} & \multirow{2}{*}{\shortstack{\textbf{LoCoMo}\\\textbf{ACC} $\uparrow$}} & \multirow{2}{*}{\shortstack{\textbf{MEME}\\\textbf{Overall} $\uparrow$}} \\
\cmidrule(lr){2-5}\cmidrule(lr){6-9}
 & @5 & @10 & @20 & @30 & @5 & @10 & @20 & @30 & & \\
\midrule
$\ell_{\mathrm{new}}$ & 65.95 & 68.67 & 70.72 & 71.40 & 75.68 & 83.25 & 90.00 & 92.50 & 92.34 & 43.28 \\
$+\,\ell_{\mathrm{replay}}$ & 69.56 & 72.07 & 73.83 & 74.44 & 78.57 & 85.36 & 91.02 & 93.26 & 91.79 & 45.50 \\
\rowcolor{ourrowbg}+ RL (full) & 68.36 & 70.97 & 72.79 & 73.46 & 77.53 & 84.77 & 90.70 & 93.24 & 94.25 & 46.29 \\
\bottomrule
\end{tabular}
\end{table}

\subsection{Ablation Study}
\label{sec:ablation_study}

\paragraph{Ablating replay and answer-driven reinforcement learning.}
\ourmethod{} learns memory formation and recall with $\ell_{\mathrm{sup}}=\ell_{\mathrm{new}}+\ell_{\mathrm{replay}}$ and refines them through the answer-driven objective $\ell_{\mathrm{down}}$ in \Cref{eq:memory_utility}. How do replay and answer-level feedback contribute to evidence retrieval and downstream performance? We compare three training variants of \ourmethod-1B in \Cref{tab:training_loss_ablation}. \textit{$\ell_{\mathrm{new}}$} supervises recall at new-question events, providing the evidence-supervision baseline. \textit{$+\,\ell_{\mathrm{replay}}$} additionally revisits earlier questions with their latest evidence annotations, testing the value of training the evolving memory to recall previously queried information. \textit{+ RL (full)} retains both evidence losses and adds embedding-space RL with answer-correctness rewards, testing the contribution of downstream feedback. Adding replay raises LoCoMo N@10 from 68.67\% to 72.07\% and R@10 from 83.25\% to 85.36\%, while MEME Overall increases from 43.28\% to 45.50\%. Adding RL then raises LoCoMo accuracy from 91.79\% to 94.25\% (+2.46 points) and MEME Overall from 45.50\% to 46.29\% (+0.79 points). These results show that replay strengthens evidence retrieval and that answer-driven RL further improves the downstream utility of the replay-trained model.

\begin{figure}[!t]
\centering
\includegraphics[width=\textwidth]{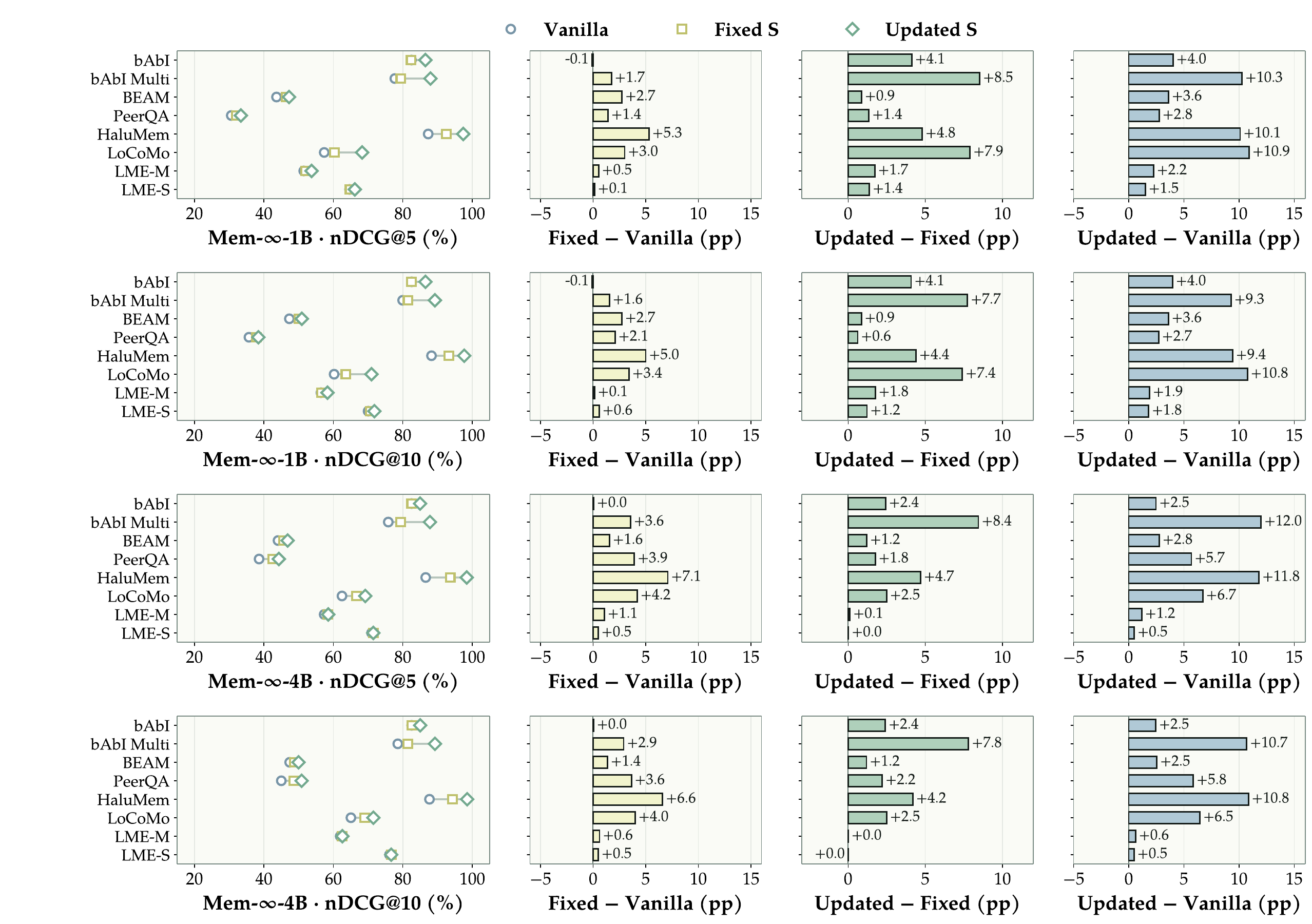}
\caption{\textbf{Contributions of learned coupling and memory-state evolution.} Rows show \ourmethod-1B at N@5 and N@10, followed by \ourmethod-4B at N@5 and N@10, on eight datasets. Vanilla is the original embedding backbone; Fixed $\mathbf S$ retains learned $\mathbf A^{(j)},\mathbf B^{(j)}$ with a constant donor-history state, averaged over five donors; Updated $\mathbf S$ uses the same coupling and a state evolved by $\mathbf F_\phi$ from the current history. The first column shows nDCG (\%); the remaining columns show Fixed minus Vanilla, Updated minus Fixed, and Updated minus Vanilla in percentage points.}
\label{fig:fixed_state_ablation}
\end{figure}

\paragraph{Disentangling learned coupling and state evolution.}
\ourmethod{} evolves the memory generator $\mathbf G_t$ through $\mathbf W_t^{(j)}=\mathbf W_0^{(j)}+\mathbf A^{(j)}\mathbf S_t\mathbf B^{(j)}$, combining learned parameter coupling with a state that changes as contexts arrive. How much does each component contribute to recall? \Cref{fig:fixed_state_ablation} compares three variants at both model scales and retrieval cutoffs $k\in\{5,10\}$ across eight datasets. \textit{Vanilla} uses the original frozen embedding backbone, establishing recall before introducing the learned memory components. \textit{Fixed $\mathbf S$} retains the learned matrices $\mathbf A^{(j)}$ and $\mathbf B^{(j)}$ but holds a nonzero state formed from another history constant throughout each run, averaging over five donor histories; this tests the learned coupling with a state that does not incorporate the current history. \textit{Updated $\mathbf S$} retains the same coupling matrices and lets $\mathbf F_\phi$ update $\mathbf S_t$ from the current history, isolating the additional contribution of context-dependent state evolution relative to Fixed. With a fixed state, the learned coupling improves N@10 on LoCoMo by 3.4 and 4.0 points for \ourmethod-1B and \ourmethod-4B, respectively, and on HaluMem by 5.0 and 6.6 points. Updating the state from the current history adds a further 7.4 and 2.5 points on LoCoMo, and 4.4 and 4.2 points on HaluMem. On bAbI Multi, state evolution adds 7.7 and 7.8 N@10 points, with corresponding N@5 gains of 8.5 and 8.4 points. The two effects also accumulate on LoCoMo, where Updated exceeds Vanilla by 10.8 and 6.5 N@10 points. Together, these results establish complementary roles for learned coupling and state evolution: the former shapes how the generator evokes evidence, while the latter adapts recall to the history it has actually observed.

\begin{figure}[!t]
\centering
\includegraphics[width=\textwidth]{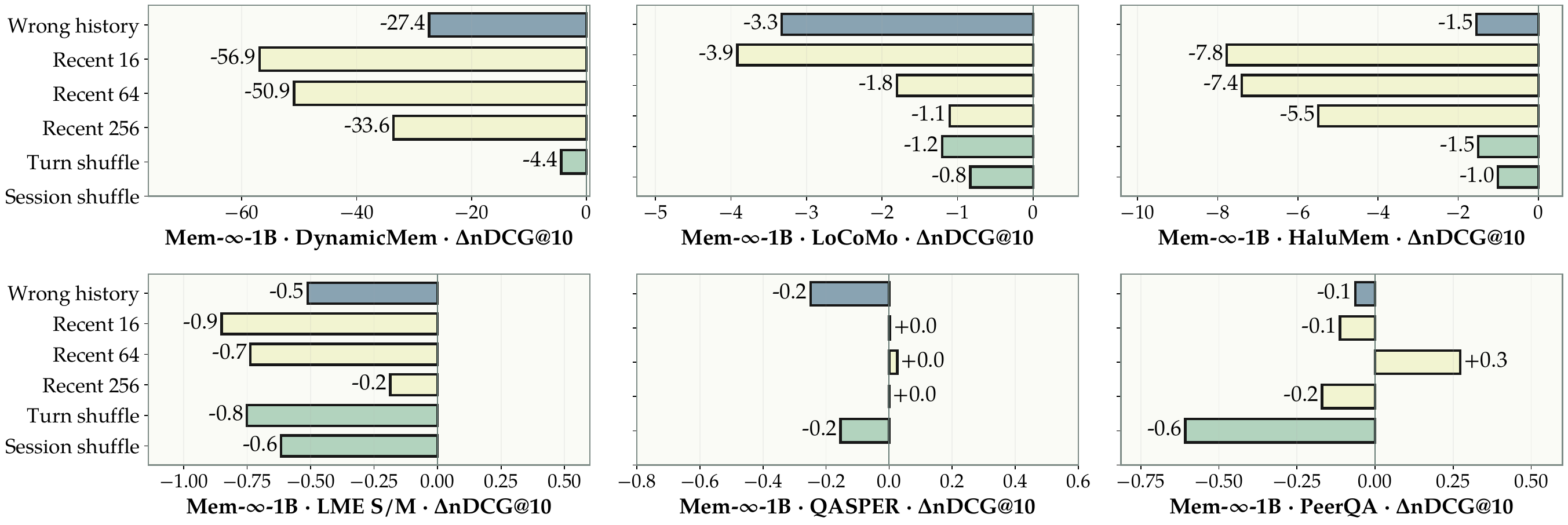}
\par\vspace{0.6em}
\includegraphics[width=\textwidth]{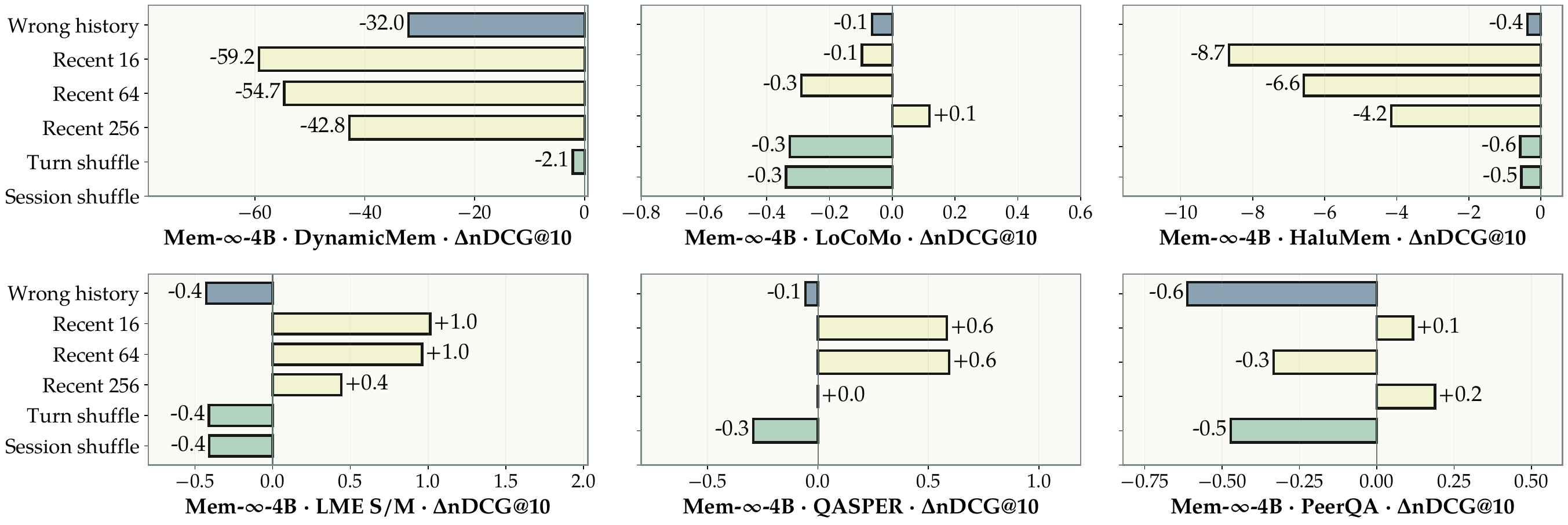}
\caption{\textbf{Effectiveness and sensitivity of the writer $\mathbf F_\phi$.} Top: \ourmethod-1B; bottom: \ourmethod-4B. The reference state $\mathbf S_t$ is formed from the full, correctly ordered visible history. Wrong history replaces that input with another history; Recent 16/64/256 supplies only the indicated number of latest writes; Turn shuffle permutes completed context units; Session shuffle permutes whole sessions while preserving their internal order. These variants test the writer's use of current-history information, earlier contexts, and chronology, respectively. Bars are paired N@10 changes (percentage points), with queries, candidates, learned parameters, and labels fixed. Donor and shuffle conditions average five runs. Panels have separate axis scales; bars show available conditions. LME S/M combines LongMemEval-S/M.}
\label{fig:writer_interventions}
\end{figure}

\paragraph{Inspecting the role of the writer's input history.}
In \ourmethod{}, the writer $\mathbf F_\phi$ converts each context embedding $\boldsymbol h_t$ into $(\boldsymbol k_t,\boldsymbol v_t,\alpha_t,\beta_t)$, which update $\mathbf S_t$ through \Cref{eq:memory_formation}. Does the writer extract information from the current history that helps later recall? We answer this question with a paired history-substitution experiment (\Cref{fig:writer_interventions}). \textit{Full history} supplies the example's complete, correctly ordered visible contexts to $\mathbf F_\phi$, preserving the memory-formation process used by \ourmethod{}. \textit{Wrong history} supplies contexts from another history while leaving the question, candidate evidence, learned parameters, and labels unchanged; results average five donor histories. This substitution changes the information written into $\mathbf S_t$ while retaining the same retrieval problem, allowing us to measure the usefulness of the current history to the writer. On DynamicMem, Wrong history reduces N@10 by 27.4 points for \ourmethod-1B and 32.0 for \ourmethod-4B. The correct history also yields higher mean N@10 on LoCoMo, HaluMem, and LongMemEval in both variants. These paired results demonstrate that $\mathbf F_\phi$ writes useful information from the current history into $\mathbf S_t$, helping $\mathbf G_t$ evoke relevant evidence.

\subsection{Sensitivity Analysis}
\label{sec:sensitivity_analysis}
\paragraph{Varying the history available to the writer.}
\ourmethod{} forms $\mathbf S_t$ by accumulating writes from the visible history $\mathbf H_t=(x_1,\ldots,x_t)$, so earlier contexts can influence the recall cue $\boldsymbol z_{t,q}$ through $\mathbf G_t$. How much of this history does the writer need for effective recall? We vary its input length while holding the question and evidence archive fixed (\Cref{fig:writer_interventions}). \textit{Full history} supplies all visible contexts and provides the reference. \textit{Recent 16} supplies only the last 16 writes, testing a short recent-history window; \textit{Recent 64} extends that window to 64 writes; \textit{Recent 256} supplies the last 256 writes. Because all variants retrieve from the same archive, their differences reflect the information available to the writer rather than changes to the candidate evidence. On DynamicMem, extending the window from 16 to 256 writes reduces the N@10 gap to Full history from 56.9 to 33.6 points for \ourmethod-1B and from 59.2 to 42.8 for \ourmethod-4B. On HaluMem, the gaps shrink from 7.8 to 5.5 and from 8.7 to 4.2 points. These results establish the value of accumulating earlier contexts into $\mathbf S_t$ for subsequent recall.

\paragraph{Perturbing the order of writes.}
The state transition in \Cref{eq:memory_formation} applies the signals produced by $\mathbf F_\phi$ to the preceding state $\mathbf S_{t-1}$, making memory formation a sequential operation. How sensitive is this operation to the order in which contexts arrive? We introduce two order perturbations alongside the correctly ordered Full history reference (\Cref{fig:writer_interventions}). \textit{Turn shuffle} permutes the completed context units $x_t$, changing their order while retaining their content. \textit{Session shuffle} permutes whole sessions but keeps the contexts inside each session in their original order, testing the importance of ordering across sessions while retaining local chronology. Both variants preserve the available historical information, question, and evidence archive, so their effects reveal the role of write order. Turn shuffle reduces DynamicMem N@10 by 4.4 points for \ourmethod-1B and 2.1 for \ourmethod-4B; Session shuffle reduces HaluMem by 1.0 and 0.5 points, respectively. Preserving the observed order therefore helps $\mathbf F_\phi$ form a state $\mathbf S_t$ that supports useful recall.

\subsection{Mechanism Analysis}
\label{sec:mechanism_analysis}
\begin{figure}[!t]
\centering
\includegraphics[width=\textwidth]{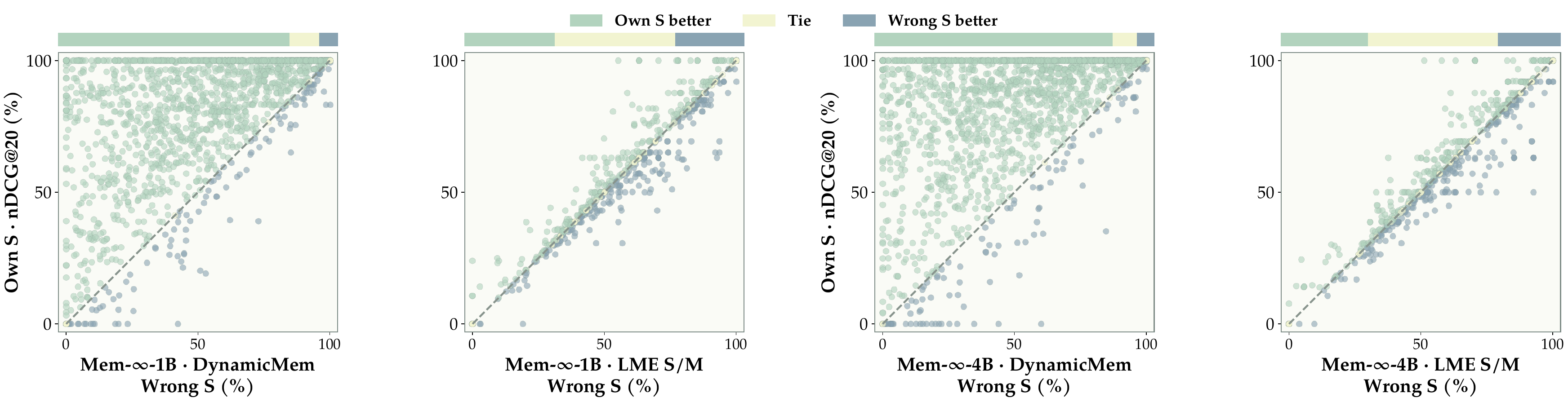}
\caption{\textbf{Effectiveness of recall cues evoked from the correct memory state.} Panels show \ourmethod-1B on DynamicMem, \ourmethod-1B on LongMemEval-S/M, \ourmethod-4B on DynamicMem, and \ourmethod-4B on LongMemEval-S/M. Own $\mathbf S$ is formed from the question's own history; Wrong $\mathbf S$ is formed from another history, with scores averaged over five donors. Each point compares their N@20 (\%), using Own on the vertical axis and Wrong on the horizontal axis. Both evoke recall cues through the same generator computation with learned parameters, question, archive, and evidence labels fixed. The diagonal denotes equal scores. Green, pale yellow, and blue denote higher, equal, and lower Own scores; strips summarize their proportions.}
\label{fig:query_history_effect}
\end{figure}

\paragraph{Probing history-specific states across individual questions.}
\ourmethod{} lets different questions evoke their own recall cues $\boldsymbol z_{t,q}$ from the memory generator $\mathbf G_t$, whose parameters depend on $\mathbf S_t$. How broadly does a state formed from the correct history help individual questions retrieve their evidence? We examine paired question-level results in \Cref{fig:query_history_effect}. \textit{Own $\mathbf S$} uses $\mathbf S_t$ formed from the question's own visible history. \textit{Wrong $\mathbf S$} uses states formed from five other histories and averages their scores. The learned parameters, question $q$, archive $\mathbf D_t$, and evidence labels remain fixed, so replacing the state changes recall through the same $\mathbf G_{\theta_0,\psi}(q;\mathbf S)$ computation defined in \Cref{eq:memory_generator}. We report each pair's N@20, measuring the quality of evidence ranked by the resulting recall cues. On DynamicMem, Own improves 83.0\% of questions for \ourmethod-1B and 85.3\% for \ourmethod-4B, with mean gains of 26.1 and 30.6 points. On combined LongMemEval-S/M, mean gains are 0.53 and 0.50 points, with improvements on 32.5\% and 31.2\% of questions. These results confirm that information accumulated in $\mathbf S_t$ helps $\mathbf G_t$ evoke useful evidence for many distinct questions in both model variants.

\begin{figure}[!t]
\centering
\includegraphics[width=\textwidth]{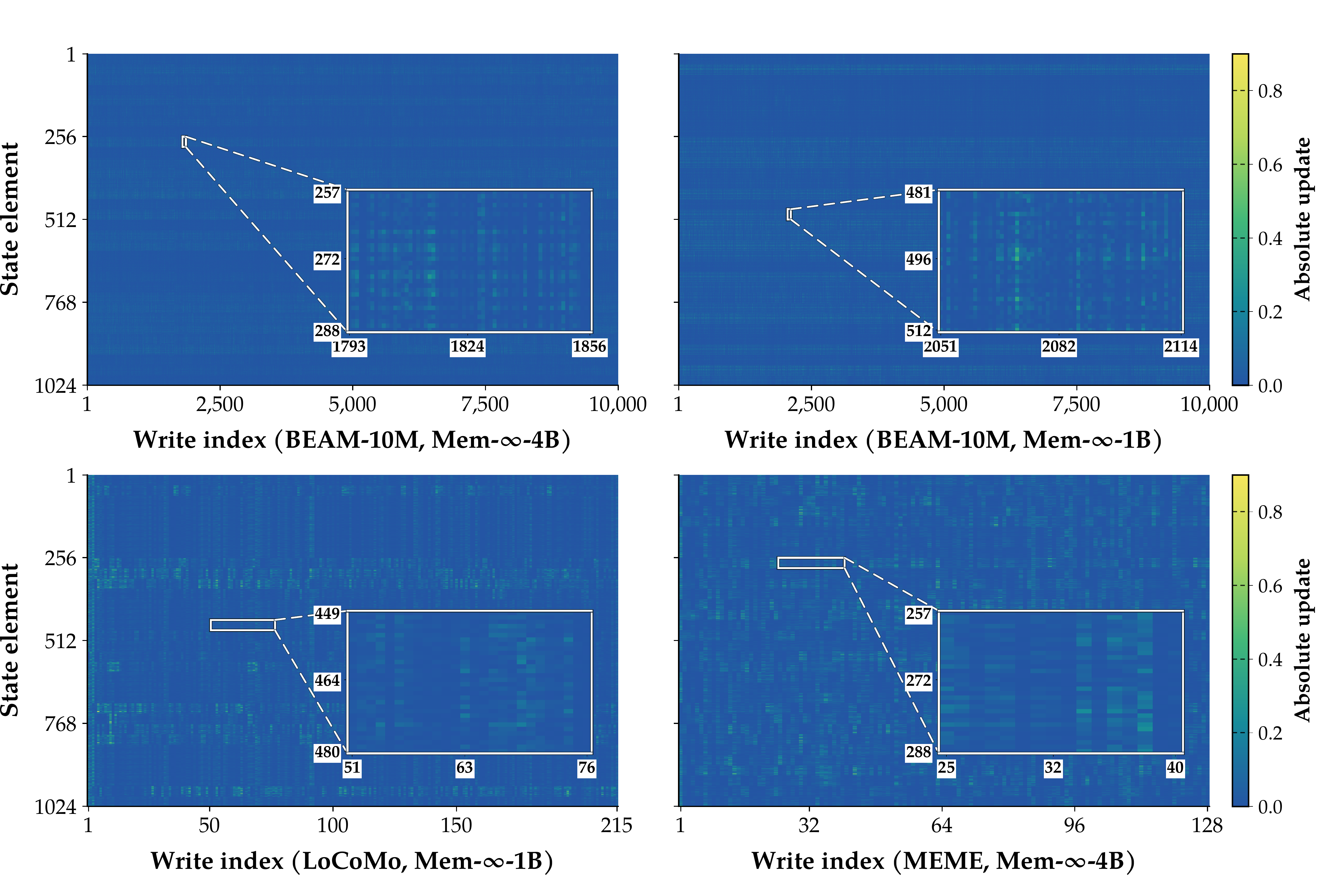}
\caption{\textbf{Selectivity of learned memory-state updates.} Color shows the absolute change between consecutive states across 1,024 displayed state elements. Columns index writes; rows index state elements. Top left: \ourmethod-4B on BEAM-10M; top right: \ourmethod-1B on BEAM-10M; bottom left: \ourmethod-1B on LoCoMo; bottom right: \ourmethod-4B on MEME. Insets enlarge the outlined regions to reveal how update magnitudes vary across coordinates and writes. The shared color scale makes these magnitudes comparable across panels.}
\label{fig:state_update_patterns}
\end{figure}

\paragraph{Tracing selective updates of the memory state.}
In \ourmethod{}, the writer $\mathbf F_\phi$ produces context-dependent keys, values, and gates that revise $\mathbf S_t$ through \Cref{eq:memory_formation}. How are these revisions distributed across memory coordinates as experience accumulates? We visualize absolute changes between successive states in \Cref{fig:state_update_patterns}. The BEAM-10M panels trace \ourmethod-4B and \ourmethod-1B over 10,000 writes; the LoCoMo and MEME panels examine \ourmethod-1B and \ourmethod-4B over shorter streams. Columns index writes; rows track state elements. Stronger revisions concentrate in particular coordinate bands. The insets reveal how their magnitudes vary from write to write, while the BEAM panels show that this structure persists throughout the displayed streams. These patterns show that the writer sustains structured revisions of its latent impression across short and long histories.

\begin{figure}[!t]
\centering
\includegraphics[width=\textwidth]{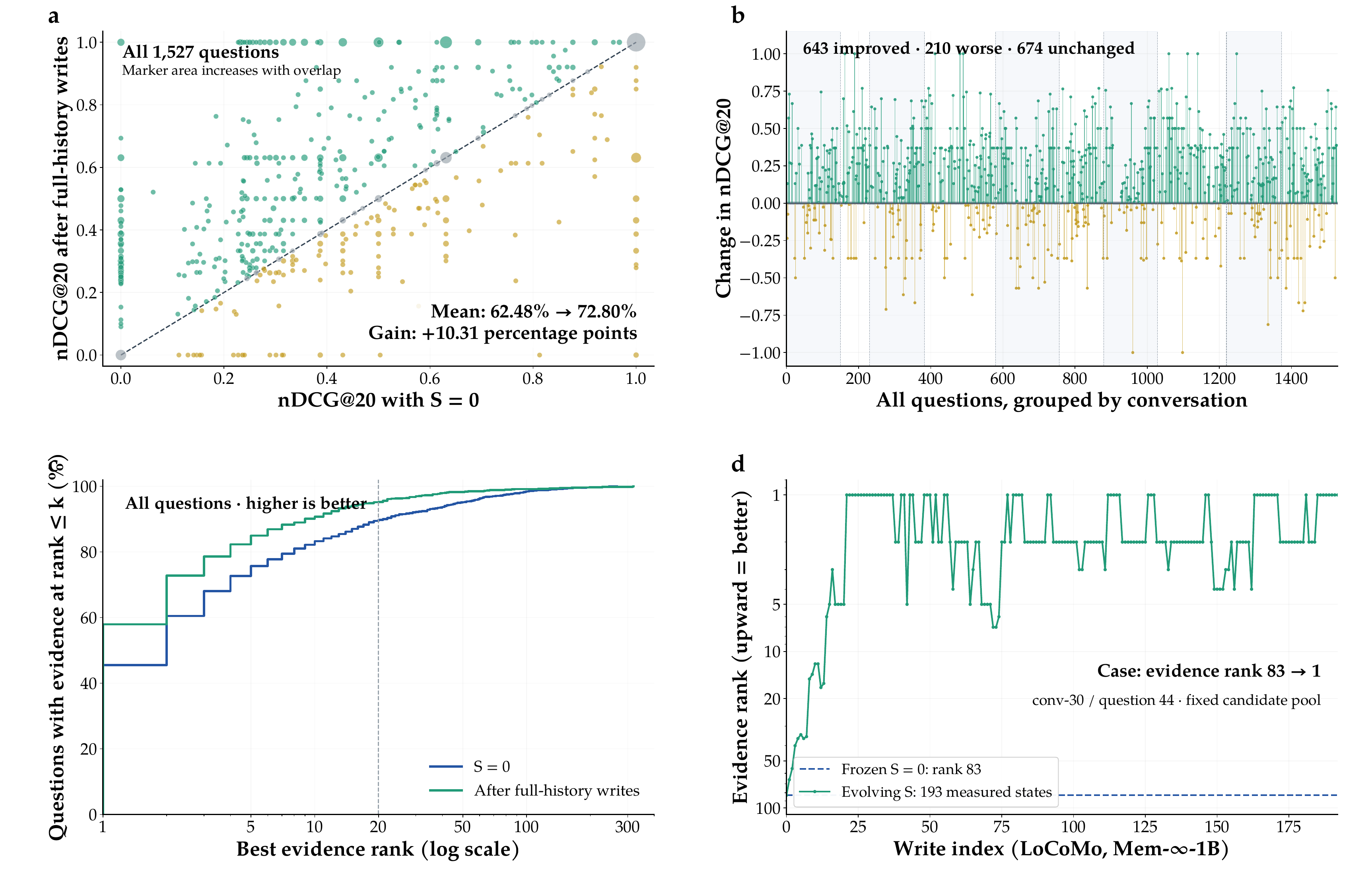}
\caption{\textbf{Contribution of accumulated memory to evidence retrieval in \ourmethod-1B.} Evaluation covers 1,527 LoCoMo questions with valid evidence labels. \textbf{(a)} N@20 after full-history writes versus the zero-state reference; marker area reflects overlapping questions. \textbf{(b)} Per-question N@20 changes, grouped by conversation. \textbf{(c)} Fraction of questions whose best relevant evidence ranks within the top $k$. \textbf{(d)} Evidence rank for one question across the initial state and 192 writes, with the final candidate pool fixed; the dashed line holds $\mathbf S=\mathbf 0$. Model parameters, questions, evidence embeddings, and candidate pools are matched between conditions. Retrieval is scored directly against binary evidence labels.}
\label{fig:state_retrieval_gain}
\end{figure}

\paragraph{Linking accumulated memory to evidence ranking.}
In \ourmethod{}, the accumulated state $\mathbf S_t$ reshapes $\mathbf G_t$, allowing the same question to evoke a different recall cue $\boldsymbol z_{t,q}$. How much does this accumulated history contribute beyond retrieval with the initial zero state? We isolate its contribution on 1,527 questions with valid evidence labels across LoCoMo's ten conversations (\Cref{fig:state_retrieval_gain}). \textit{Zero state} holds $\mathbf S=\mathbf 0$, providing the reference before any history is written. \textit{Full-history writes} forms the state by processing the complete conversation in its original order. Both use \ourmethod-1B with identical learned parameters, questions, evidence embeddings, and per-question candidate pools; questions read the state without updating it. The question-level comparisons and evidence-rank distributions measure how this state change affects recall. Mean N@20 rises from 62.5\% to 72.8\%, a gain of 10.3 points, and all ten conversations improve in mean N@20. The evidence-rank curve also shows that more questions place relevant evidence near the top of the retrieved list. To inspect how these gains emerge, the final panel follows one question through 192 writes with its final candidate pool held fixed: the relevant evidence moves from rank 83 to rank 1. Together, these results establish that accumulated history in $\mathbf S_t$ improves the generator's ability to locate relevant evidence within the same archive.

\begin{figure}[!t]
\centering
\includegraphics[width=\textwidth]{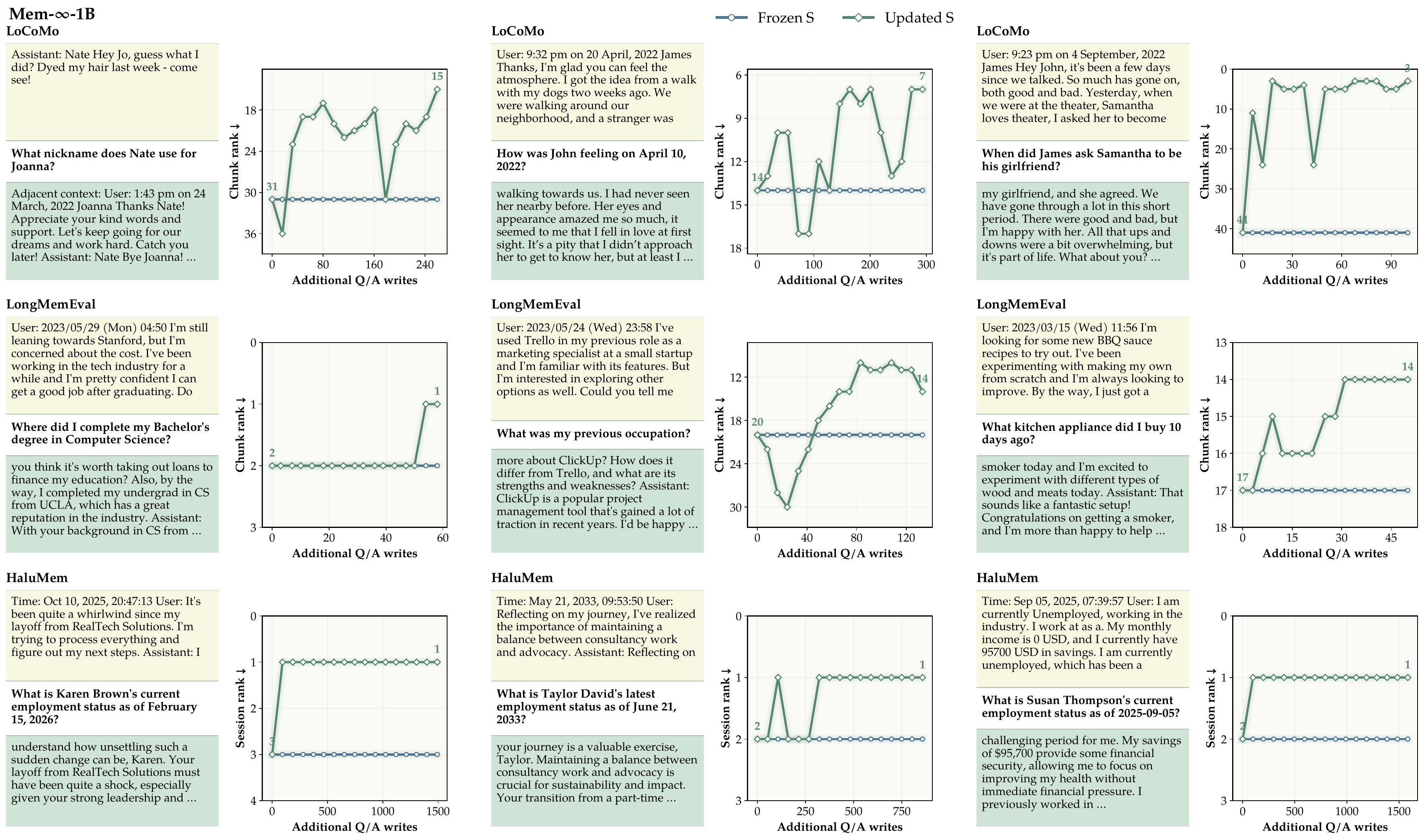}
\caption{\textbf{Effectiveness of continued memory-state updates for recalling earlier evidence.} Nine \ourmethod-1B cases: LoCoMo~\citep{maharana2024locomo}, LongMemEval-S~\citep{wu2024longmemeval}, and HaluMem~\citep{chen2026halumem} occupy the top, middle, and bottom rows. Blue circles hold $\mathbf S_{t_0}$ fixed; green diamonds update $\mathbf S_t$ from later dialogue contexts. The horizontal axis counts these additional writes. Each curve contains 17 evaluation points with the question, candidate pool, and gold labels fixed. Lower rank is better and appears higher: LoCoMo and LongMemEval-S rank gold chunks; HaluMem ranks gold sessions using the maximum score of their constituent chunks. Boxes display gold-evidence excerpts, with adjacent context explicitly labelled. The initial probe is the first evidence-complete prefix for LoCoMo and LongMemEval-S and the original question time for HaluMem. Measurements use a BF16 backbone with FP32 writing and scoring.}
\label{fig:streaming_cases}
\end{figure}

\subsection{Case Study}

\label{sec:case_study}
We now follow individual memories as later contexts reshape $\mathbf S_t$, asking how the same question comes to retrieve earlier evidence more effectively. Nine cases spanning LoCoMo, LongMemEval-S, and HaluMem trace this process and connect state evolution to the evidence recovered (\Cref{fig:streaming_cases}).
\paragraph{Following earlier evidence through continued writes.}
In \ourmethod{}, the writer $\mathbf F_\phi$ updates $\mathbf S_t$ as dialogue contexts arrive, reshaping how $\mathbf G_t$ evokes the recall cue $\boldsymbol z_{t,q}$. Can these later writes strengthen access to evidence already available for an earlier question? \Cref{fig:streaming_cases} examines nine illustrative cases with \ourmethod-1B. \textit{Frozen $\mathbf S$} holds the state at the initial probe $t_0$; \textit{Updated $\mathbf S$} processes successive dialogue contexts. The question, candidate archive, evidence labels, and learned parameters remain fixed across 17 evaluation points per case. This paired comparison isolates continued memory formation, and the trajectories show improved recall of earlier evidence as $\mathbf S_t$ evolves.

\paragraph{Recovery of conversational and personal facts.}
The same evolving $\mathbf G_t$ must support questions about different aspects of a history. How do continued writes affect recall of these facts? The LoCoMo cases span a nickname, a dated experience, and a relationship event; their gold-chunk ranks improve from 31, 14, and 41 to 15, 7, and 3, respectively. In LongMemEval-S, questions about education, a previous occupation, and an appliance purchase improve from ranks 2, 20, and 17 to 1, 14, and 14. These cases demonstrate that continued memory formation can strengthen access to diverse facts within the accumulated history.

\paragraph{Retention of evidence for time-specific questions.}
As $\mathbf S_t$ incorporates later dialogue, an earlier question can still evoke evidence tied to its original time point. Does this evidence remain accessible over a long continuation? The three HaluMem employment-status questions retain their original evidence labels while the writer processes another 1,492, 857, and 1,584 contexts. Their gold-session ranks improve from 3, 2, and 2 to 1 in all three cases. Continued writes therefore preserve and strengthen access to the evidence required by these time-specific questions.

\section{Conclusion}
We introduce \ourmethod{}, a family of test-time evolving memory embedding models (\ourmethod-1B and \ourmethod-4B) that realizes \emph{impressionistic generative memory}.
A learned writer accumulates incoming contexts into a compact associative state, reshaping the memory generator's attention projections through low-rank parameter coupling.
Each question evokes a hazy memory embedding just in time to retrieve evidence encoded by a fixed backbone.
We jointly train memory formation and recall with contrastive evidence supervision, replay, and answer-driven embedding-space reinforcement learning; test-time evolution proceeds through lightweight forward state updates.
With naive RAG, \ourmethod-4B reaches 95.0\% LoCoMo accuracy, surpassing reported results from Zep, EverMemOS, Mem0, and SimpleMem; with simple multi-turn agentic RAG, it reaches 77.0\% on BEAM-1M, exceeding Hindsight's 73.9\%.
Combining \ourmethod-1B with EverOS further raises HaluMem-Medium correctness from 81.3\% with naive RAG to 87.8\%, showing that learned recall also strengthens established memory harnesses.
Extensive ablations and mechanism analyses establish complementary roles for learned parameter coupling, history-dependent state evolution, and replay in improving recall and preserving access to earlier evidence.
Together, these findings support impressionistic generative memory as a practical foundation for persistent personal assistants and agents that turn long, changing histories into useful decisions.
The broader promise is to make the model itself an evolving carrier of experience: learning how memory is formed and evoked brings the dynamics of remembering within the reach of scalable, end-to-end learning.

\section*{Authors}
Guibin Zhang, Chuanrui Hu, Yafeng Deng, Shuicheng Yan
\vspace{0.7cm}

\renewcommand{\bibfont}{\fontsize{9.2pt}{11.5pt}\selectfont}
\bibliographystyle{plainnat}
\bibliography{references}

\end{document}